%% file: main.tex
\documentclass[10pt,twocolumn,letterpaper]{article}

\usepackage[pagenumbers]{paperstyle}

\input{preamble}
\definecolor{linkblue}{rgb}{0.21,0.49,0.74}
\usepackage[pagebackref,breaklinks,colorlinks,allcolors=linkblue]{hyperref}

\title{4DTac: Imagining Touch from Visual Geometry for Contact-Rich Manipulation}

\author{
Haoming Li$^{1}$ \qquad Yezhou Yang$^{1}$ \qquad Taha Shaheen$^{1}$ \qquad Xuechao Zhang$^{1}$\\
Tingyu Zhang$^{2}$ \qquad Heni Ben Amor$^{1}$ \qquad Yu Zhang$^{1}$ \qquad Xu Xie$^{3}$\\[0.5em]
$^{1}$Arizona State University \qquad $^{2}$Neural Motion Inc. \qquad $^{3}$Physical AI Stealth Startup\\[0.5em]
{\small\url{https://haoming99.github.io/4DTac}}
}

\hypersetup{
  pdftitle={4DTac: Imagining Touch from Visual Geometry for Contact-Rich Manipulation},
  pdfauthor={Haoming Li, Yezhou Yang, Taha Shaheen, Xuechao Zhang, Tingyu Zhang, Heni Ben Amor, Yu Zhang, Xu Xie}
}

\begin{document}
\maketitle
\input{sec/0_abstract}

\input{sec/1_intro}
\input{sec/2_related}
\input{sec/3_method}

\input{sec/4_experiment}
\input{sec/5_conclusion}
\input{sec/6_aistatement}
{
    \small
    \bibliographystyle{ieeenat_fullname}
    \bibliography{main}
}

\input{sec/X_suppl}

\end{document}

%% file: sec/0_abstract.tex
\begin{abstract}
Tactile sensing is critical for contact-rich manipulation, yet tactile sensors remain costly, fragile, and absent from most robot datasets. We present 4DTac, which lets robot policies perceive and predict contact without tactile hardware by treating touch as 3D geometry. 4DTac introduces three components. (i)~A geometry-driven procedure that synthesizes pseudo-tactile signals from object geometry and pose. (ii)~A lightweight 3D-aware renderer that infers these signals from camera-derived scene geometry and robot kinematics alone, enabling sensor-free deployment. (iii)~A dedicated tactile expert that integrates the rendered signals into a world action model as a 4D tactile modality, jointly predicting tactile dynamics, video, 3D pointmaps, and actions. Without a tactile sensor, adding 4DTac raises the world action model flex-$\pi$ on the touch-centric UniVTAC benchmark from 78.8\% to 82.8\%, above the sensor-reading TacDyn-WAM, and a Code-as-Policies pipeline from 64.0\% to 97.4\%; flex-$\pi$ + 4DTac reaches 98.7\% and 92.3\% on LIBERO and LIBERO-Plus. On real tactile data, rendered images keep the open-loop errors of the visuo-tactile policy VTAM far closer to those with its GelSight input than with no contact. Fine-tuned only in a digital twin, flex-$\pi$ + 4DTac raises zero-shot success over flex-$\pi$ on a real UR5 arm without tactile sensors from 63.3\% to 73.3\%.
\end{abstract}

%% file: sec/1_intro.tex
\section{Introduction}
\label{sec:intro}

\begin{figure}[t]
  \centering
  \includegraphics[width=\linewidth]{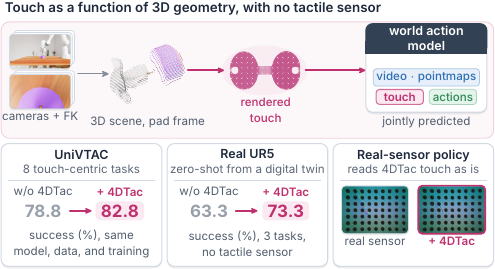}
  \caption{\textbf{4DTac renders touch from 3D geometry} in each pad's frame, and a world action model predicts it with video, pointmaps, and actions. With no tactile sensor, adding 4DTac raises success in simulation and on a real robot, and a policy trained on a real GelSight sensor can read its touch as is.}
  \label{fig:teaser}
\end{figure}

Contact-rich manipulation is decided at the interface between the fingers and the object, and that interface is what cameras see worst. World action models (WAMs), which jointly predict future observations and actions, have become a strong foundation for robot policies~\cite{motus2025,yan2026flexpi,chen2026uniwam,wang2026patchwam}, and recent ones also predict geometry, such as pointmaps~\cite{yan2026flexpi}, depth and point tracks~\cite{hung2026modar}, or the motion of scene points~\cite{huang2026pointworld,duisterhof2026pointzero}. These models predict where things will be, but not whether and where they touch. Cameras alone rarely resolve the contact: on UniVTAC~\cite{chen2026univtac}, a gripper pad spans about 6.4 pixels in a head camera roughly 1\,m away and is occluded by the grasped object at the moment of contact.

Tactile world action models add touch as one more predicted stream~\cite{neoteai2026n0twam,wang2026tacdynwam,yuan2026dextacwam,zhou2026agilewam,yuan2026vtam,wu2026tactilewam}, and predicting tactile dynamics helps on contact-rich tasks. These models, however, tie touch to the sensor, which makes touch hard to scale: sensor types differ in channels, layout, and sampling rate, so their data cannot be pooled, every hour of data needs a sensorized hand touching the world~\cite{han2026lingbottouch}, and camera-based sensors wear with use~\cite{cottrell2026durable}. Tactile foundation models learn a space shared across sensors from thousands of hours of recordings~\cite{han2026lingbottouch,yuan2026ftp1}, and tactile WAMs train on sensor-equipped robots, such as much of the 30{,}000-plus hours behind N0-TWAM~\cite{neoteai2026n0twam}, or on simulators with a model of each sensor~\cite{wang2021tacto,si2022taxim,akinola2025tacsl,nguyen2024tacex}, which benchmarks such as LIBERO~\cite{liu2023libero} lack. Either way, the robot needs a sensor at test time. Methods that drop the sensor at deployment either keep contact implicit~\cite{bronars2026blind} or still take their supervision from a sensor~\cite{sannikov2026hapticwam,chen2026viewforce,li2026felt}. Touch without tactile hardware therefore poses two challenges: \textit{where tactile supervision comes from when no sensor is available}, and \textit{how touch is inferred at test time when the contact is hidden from the cameras}.

Our key insight is that touch can be treated as 3D geometry (\cref{fig:teaser}). The image of a GelSight-style sensor~\cite{yuan2017gelsight} is largely determined by how far an object presses into the gel, that is, by the object's geometry and pose in the pad's frame, a premise that geometry-based tactile simulators also share~\cite{wang2021tacto,si2022taxim}. Where tactile foundation models learn a space shared across sensors, we compute touch from contact geometry, which no sensor has to measure. Forward kinematics ties this pad-frame geometry to the scene geometry that a world action model already predicts, so touch becomes one more geometric quantity of the scene and, over time, a 4D tactile modality. Built on this insight, we propose \textbf{4DTac}, which gives a robot policy a sense of touch with no tactile sensor on the robot and no tactile reading among its inputs or training targets (\cref{fig:method}).

First, for supervision, a geometry-driven procedure computes a \textbf{pseudo-tactile canvas}, a GelSight-format image of contact depth and shear for each finger pad, from privileged object meshes and poses. Unlike tactile simulators, which model a particular sensor inside a physics engine, it needs only geometry, so it adds touch to data that never had it, such as replayed LIBERO demonstrations and a UR5 digital twin. Second, for deployment, a 1.9M-parameter 3D-aware renderer infers the canvas from the robot's kinematic history and from pad-frame scene geometry, estimated by MoGe-3~\cite{kong2026moge3} from camera images. Unlike sensor-free methods that distill a teacher reading a tactile sensor~\cite{sannikov2026hapticwam}, the renderer distills privileged geometry~\cite{lopezpaz2016unifying,chen2020learning}.

Third, for prediction, a dedicated tactile expert joins the Mixture-of-Transformers of a world action model, such as flex-$\pi$~\cite{yan2026flexpi}, and shares joint attention with its video and action experts. The model jointly denoises tactile dynamics, video, DINOv3 features~\cite{simeoni2025dinov3}, 3D pointmaps, and actions with flow matching. Unlike 3D-aware world action models, 4DTac also predicts whether and where the robot touches the scene, and unlike tactile world action models, it needs no sensor to do so. We initialize the expert from N0-TWAM~\cite{neoteai2026n0twam}, which brings in a prior learned from tactile sensors. For code-based policies~\cite{liang2023cap}, the same supervision instead yields scalar contact quantities from images.

Overall, our contributions can be summarized as follows:
\begin{itemize}
  \item A geometry-driven procedure that synthesizes pseudo-tactile signals from object geometry and pose.
  \item A lightweight 3D-aware renderer that infers these signals from camera-derived scene geometry and robot kinematics alone, enabling sensor-free deployment.
  \item A dedicated tactile expert that integrates the rendered signals into a world action model as a 4D tactile modality, jointly predicting tactile dynamics, video, 3D pointmaps, and actions.
  \item Experiments adding 4DTac to flex-$\pi$ and Code-as-Policies. Without a tactile sensor, flex-$\pi$ + 4DTac reaches 82.8\% on UniVTAC, above flex-$\pi$ (78.8\%) and the sensor-reading TacDyn-WAM~\cite{wang2026tacdynwam} (81.5\%) but below the per-task N0-TWAM (84.5\%), and raises real UR5 success over flex-$\pi$ from 63.3\% to 73.3\%; Code-as-Policies + 4DTac reaches 97.4\% on UniVTAC (64.0\% without).
\end{itemize}

%% file: sec/2_related.tex
\section{Related Work}
\label{sec:related}

\subsection{World Action Models}
\label{sec:related_wam}

Vision-language-action models map observations and language directly to actions~\cite{black2024pi0,pertsch2025fast,pi2025pi05,kim2025openvlaoft,bu2025univla}, some with auxiliary frame generation~\cite{cen2025worldvla,wang2025unifiedvla} or depth and semantic forecasts~\cite{zhang2025dreamvla}. World action models (WAMs) additionally predict how the scene evolves with pretrained generators, either a video generator coupled to an action expert in a Mixture-of-Transformers~\cite{motus2025,chen2026uniwam,yan2026flexpi} or a single transformer that denoises action patches with the future frame~\cite{wang2026patchwam}, and have been extended with skill programs~\cite{liu2026agenticwam}, self-improvement~\cite{zhou2026evowam}, and code or API interfaces~\cite{liang2023cap,darwin2026harnesspai,pokebot2026roboapi}. Recent models also predict geometry: pointmaps~\cite{yan2026flexpi}, depth and point tracks~\cite{hung2026modar}, metric 3D grounding~\cite{zhang2026gam}, scene point flows~\cite{huang2026pointworld,duisterhof2026pointzero}, or particle-voxel latents~\cite{wang2026worldsim3d}. They predict where the scene moves, but not whether and where the robot touches it; 3D World Simulator~\cite{wang2026worldsim3d} also predicts tactile particles, but learns them from fingertip sensors and takes actions as input.

\subsection{Touch in Robot Manipulation}
\label{sec:related_touch}

Visuo-tactile policies use touch through learned representations~\cite{george2024vital,chen2026univtac,xu2026vtmuse}, tactile feedback within action chunks~\cite{zhou2026tacforcing}, joint action-touch latents~\cite{zheng2026ila}, whole-arm tactile skins~\cite{madan2026tactic}, or in-context reading by a multimodal model~\cite{yang2026tactalent}. Tactile world models and WAMs further predict how touch evolves~\cite{higuera2026vtwm,zheng2026omnivta,lou2026dreamtac,zang2026tacforesight,wu2026tactilewam,tian2026vtwam,yuan2026vtam,yuan2026dextacwam,zhou2026agilewam,wang2026tacdynwam}, and N0-TWAM~\cite{neoteai2026n0twam} scales a tactile expert in a Mixture-of-Transformers WAM with more than 30{,}000 hours of pretraining data. Tactile foundation models learn representations shared across sensors~\cite{zhao2024t3,feng2025anytouch,yuan2026ftp1,han2026lingbottouch}. All of them learn touch from tactile readings or read them in context, and need a sensor to use touch at test time; without one, N0-TWAM falls back to vision and ignores touch.

Without real sensors, tactile simulators render sensor images from simulated contact~\cite{wang2021tacto,si2022taxim,akinola2025tacsl,nguyen2024tacex}, as in UniVTAC~\cite{chen2026univtac}. Their geometric front end resembles ours, but each is tied to particular sensor hardware and a physics engine, and benchmarks such as LIBERO~\cite{liu2023libero} include none. Generative methods synthesize tactile images from real tactile references or paired tactile data~\cite{luo2025controltac,li2019connecting}, or translate between sensors through depth~\cite{rodriguez2025crosssensor}. Sensor-free policies keep contact implicit~\cite{bronars2026blind}, estimate grasp force from gripper deformation calibrated against force sensors~\cite{chen2026viewforce}, pretrain with touch~\cite{george2024vital}, generate touch from vision with a model trained on real tactile recordings~\cite{li2026felt}, or distill a teacher that reads tactile sensors~\cite{sannikov2026hapticwam}, a form of learning with privileged information~\cite{lopezpaz2016unifying,chen2020learning}. 4DTac instead computes a GelSight-format canvas from object meshes and poses (\cref{sec:method_canvas}), learns to render it from camera-derived geometry, and feeds it to a tactile expert initialized from N0-TWAM, inheriting part of its sensor-learned prior while reading no tactile data in its own training or at test time.

%% file: sec/3_method.tex
\section{Method}
\label{sec:method}

\begin{figure*}[t]
  \centering
  \includegraphics[width=\textwidth]{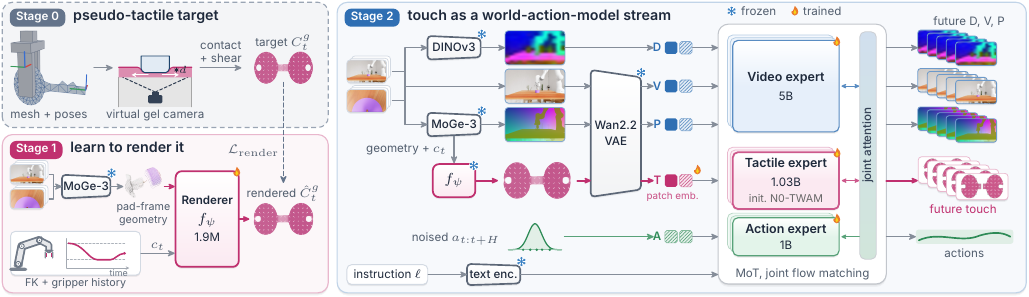}
  \caption{\textbf{Overview of 4DTac.} Stage~0 computes a pseudo-tactile canvas $(d, s_x, s_y)$ for each pad from privileged simulator geometry. Stage~1 trains a 1.9M-parameter renderer $f_\psi$ to reproduce it from pad-frame scene geometry and kinematics, which a real robot has. Stage~2 adds the frozen renderer's canvas to a world action model as a stream that a dedicated tactile expert processes and that is denoised jointly with video and actions. Images show one held-out UniVTAC frame (Pull-out Key), and arrows mark shear.}
  \label{fig:method}
\end{figure*}

4DTac rests on one premise: the response of a gel pad is determined by the contact geometry near the pad. A 3D estimate of the scene around the pads, together with the pads' poses, therefore determines the tactile image. We realize this premise in three stages (\cref{fig:method}). \textbf{Stage~0} computes a pseudo-tactile target from privileged simulator geometry (\cref{sec:method_canvas}). \textbf{Stage~1} trains a lightweight renderer to reproduce that target from inputs a real robot has, camera-derived geometry and forward kinematics (\cref{sec:method_renderer}). \textbf{Stage~2} freezes the renderer and adds its output to a world action model as a stream that is jointly denoised with video and actions (\cref{sec:method_wam}). For policies that read a few numbers rather than an image, such as Code-as-Policies~\cite{liang2023cap}, the same privileged supervision trains an image estimator of scalar contact quantities instead (\cref{sec:exp_setup}).

\subsection{Preliminaries}
\label{sec:method_prelim}

\paragraph{World action models and flex-$\pi$.}
Following Motus~\cite{motus2025}, flex-$\pi$~\cite{yan2026flexpi}, and N0-TWAM~\cite{neoteai2026n0twam}, a \textbf{world action model (WAM)} jointly models future observations and an action chunk, $p(o_{t+1:t+k}, a_{t:t+H} \mid o_{\le t}, \ell)$, given past observations and an instruction $\ell$. We describe 4DTac on flex-$\pi$, which represents each observation with RGB frames (V), DINOv3~\cite{simeoni2025dinov3} features (D), and 3D pointmaps (P); RGB and pointmaps are encoded by the frozen Wan2.2 VAE~\cite{wan2025}. A Mixture-of-Transformers (MoT) processes the sequence $[\mathrm{V} \,|\, \mathrm{D} \,|\, \mathrm{P} \,|\, \mathrm{A}]$ with a 5B video expert shared by V, D, and P and a 1B action expert; attention is one-way, as action tokens read the visual streams but not the reverse. Every stream, with an action chunk of $H = 32$ steps, is trained with flow matching: for a clean latent $x_1$, noise $x_0$, and time $\tau \in [0, 1]$,
\begin{equation}
  \mathcal{L}_{\mathrm{FM}} = \mathbb{E}\big\| v_\theta(x_\tau, \tau, c) - (x_1 - x_0) \big\|^2,
\end{equation}
with $x_\tau = \tau x_1 + (1-\tau) x_0$, where $c$ is the conditioning context; timestep sampling and loss weighting follow flex-$\pi$ (Appendix).

\paragraph{Problem setting.}
A parallel-jaw gripper has finger pads $g \in \{l, r\}$ that could each carry a GelSight-style sensor; UniVTAC simulates such sensors, while LIBERO, our digital twin, and the real UR5 have none. No tactile reading enters any input or loss.

\subsection{Pseudo-Tactile Canvas from Contact Geometry}
\label{sec:method_canvas}

\paragraph{Canvas.}
We represent touch with a \textbf{pseudo-tactile canvas}: for each pad $g$ and time $t$, a tile $C_t^g \in [-1, 1]^{3\times128\times128}$ holding contact depth $d$ and two signed shear components $(s_x, s_y)$, where $d = -1$ denotes no contact; shear is kept only where $d > -0.9$ and set to a dataset-specific constant elsewhere (Appendix). The tile matches the simulator's tactile tensor in shape, value range, and channel order. The two tiles fill the top row of a $256\times256$ $2\times2$ grid that the Wan2.2 VAE encodes like an RGB frame; the bottom row is $-1$ in all channels.

\paragraph{Rendering through the gel camera.}
We pose every object mesh, including fixtures, and express its vertices in the frame of pad $g$:
\begin{equation}
  M^{g}(t) = \big(p_{o}(t) + M^{o} R_{o}(t)^{\top} - p_{g}(t)\big)\, R_{g}(t),
\end{equation}
where the rows of $M^o$ are vertices in the object frame, $(p_o, R_o)$ is the object pose, and $(p_g, R_g)$ the pad pose. A GelSight-style sensor images its gel with an internal pinhole camera, so we rasterize $M^g$ through that camera's intrinsics ($240\times320$ pixels, $f_x = f_y = 320$, depth clipped to 24--34\,mm) and downsample to $128\times128$ by area averaging. The canvas thus samples the scene like the sensor.

\paragraph{Contact and shear.}
From the rendered depth $z(u)$ at pixel $u$ we take the penetration $h(u) = \max(0, z_0 - z(u))$ relative to the far clip plane $z_0 = 34$\,mm of the gel camera and the pad-frame normal $n(u)$. A pixel is in contact if the surface is close to the pad and faces it, with a depth scale $\Delta = 8$\,mm:
\begin{equation}
  d(u) = 2\,\mathrm{clip}\big(\mathrm{clip}(\tfrac{h(u)}{\Delta},0,1) \cdot \mathrm{clip}(-n_z(u),0,1),0,1\big) - 1.
\end{equation}
The gel is nearly incompressible, so material pressed in along the normal flows out sideways. Under volume conservation in a thin layer, the lateral displacement is the gradient of a potential driven by the penetration:
\begin{equation}
  \nabla^2 \phi = h \;\text{in}\; \Omega, \quad \phi = 0 \;\text{on}\; \partial\Omega, \quad (s_x, s_y) = \gamma\, \nabla \phi,
\end{equation}
where $\Omega$ is the pad and the Dirichlet condition models its free perimeter. A single global gain $\gamma$ is fitted once to the mean shear magnitude of UniVTAC's simulated readout, which is otherwise used only for validation. Shear is computed from penetration, so it presents the imprint in a sensor's three-channel format without adding information beyond $d$; friction and incipient slip are not observable from geometry. \Cref{sec:exp_ablation} tests whether exposing shear helps.

\paragraph{Fidelity.}
Against UniVTAC's simulated readout over 12 episodes per task, the canvas reaches a contact correlation of 0.882, a shear correlation of 0.697, and a silhouette IoU of 0.738. The canvas is largely static within a task: a per-task mean canvas already reaches a correlation of 0.838 on held-out episodes, and $d$ is essentially the contact silhouette plus about 1\,mm of shape.

\paragraph{Simulators without tactile sensors.}
For LIBERO, we replay each demonstration in MuJoCo, align it frame by frame with the dataset episode, and attach two virtual gel cameras with the same specification to the Panda fingertips, so the shear gain carries over unchanged; 15 of the 1{,}711 training demonstrations could not be aligned and are excluded for both 4DTac and flex-$\pi$. The UR5 digital twin gets virtual gel cameras on the Robotiq 2F-85 in the same way.

\subsection{Rendering Touch from Camera Geometry}
\label{sec:method_renderer}

Stage~0 is privileged, so it serves only as a teacher. At deployment neither camera observes the imprint (Appendix), and unprojecting monocular depth onto the pad correlates with the true pad-frame geometry at only $|\mathrm{corr}| = 0.029$. A \textbf{pseudo-tactile renderer} $f_\psi$ therefore infers the canvas from the 3D scene near the gripper, expressed in each pad's frame, and from the gripper's kinematic history. This is privileged-information distillation~\cite{lopezpaz2016unifying,chen2020learning}: geometry defines the target, and cameras and kinematics define the input.

\paragraph{Pad-frame geometry tokens.}
For each view we obtain a pointmap from frozen MoGe-3~\cite{kong2026moge3}. We transform points and normals into each pad's frame, $y^g = (y^w - p_g) R_g$, and average them over a $14\times14$ grid into tokens of 7 values (mean position, mean unit normal, valid fraction). The head-view grid covers a window centered between the two pads and keeps points within 300\,mm of the pad; the wrist-view grid covers the full frame. This gives 392 tokens per view and frame; scale handling is in the Appendix.

\paragraph{Kinematic condition.}
The 18-dimensional condition $c_t$ holds the two pad poses from forward kinematics and the current finger separation, its running minimum and maximum, and the separation above the minimum, all computable online from frames $0$ to $t$. Motion- and time-derived terms are excluded (Appendix).

\paragraph{Architecture and objective.}
A visual branch embeds each view's tokens and pools them with 8 learned queries per view into $\eta_t \in \mathbb{R}^{192}$; the same encoder on the first frame gives $\eta_0$, so $\eta_t - \eta_0$ tracks episode progress without recurrent state. An MLP maps $c_t$ to $e_t$, and the fused state $\zeta_t = \mathrm{MLP}([e_t, \eta_t, \eta_t - \eta_0])$, with a pad embedding, gives a 64-dimensional code $k_t^g$ over a learned basis $B \in \mathbb{R}^{64\times3\times32\times32}$:
\begin{equation}
  \hat{C}_t^{g} = \tanh\big(\mathcal{R}(\mathrm{Up}( \textstyle\sum_{j} k_{t,j}^{g} B_j + b ),\, \zeta_t)\big),
\end{equation}
where $b$ is initialized to the no-contact value, $\mathrm{Up}$ is $\times4$ bilinear upsampling, and $\mathcal{R}$ is a FiLM-modulated~\cite{perez2018film} residual refiner. The low-rank decoder suits the smooth canvas, and the 8-query pooling is the main regularizer against memorizing episodes. The renderer has 1.9M parameters and is trained on each pad tile with
\begin{equation}
\begin{split}
  \mathcal{L}_{\mathrm{render}} ={}& \mathcal{L}_1^{\mathrm{c}}(\hat{d}, d) + \mathcal{L}_1^{\mathrm{nc}}(\hat{d}, d) + 2\,\mathcal{L}_1(\hat{s}, s) \\
  &+ 0.5\,\mathcal{L}_1\big(\mathrm{Sobel}(\hat{d}), \mathrm{Sobel}(d)\big) \\
  &+ 0.5\,\big|\bar{\hat{d}} - \bar{d}\big|,
\end{split}
\end{equation}
where $\mathcal{L}_1^{\mathrm{c}}$ and $\mathcal{L}_1^{\mathrm{nc}}$ average the depth error over contact and no-contact pixels to balance the classes, the Sobel term counters L1 blur, and the last term matches the pad-averaged contact field $\bar{d} = |\Omega|^{-1}\sum_{u} d(u)$, taken over all pixels of the tile. Splits and schedule are in the Appendix.

\paragraph{Renderer accuracy.}
We score the renderer by its skill over the per-task mean canvas, $S = 1 - \mathcal{L}_1^{\mathrm{c}}(f_\psi) / \mathcal{L}_1^{\mathrm{c}}(\text{mean})$, where $S > 0$ beats a predictor that knows the task but sees no input. On held-out episodes of the training tasks, $S = 0.578$ on UniVTAC and $0.738$ on LIBERO.

\subsection{Touch as a World-Model Stream}
\label{sec:method_wam}

Stage~2 keeps the flex-$\pi$ backbone and adds touch the way flex-$\pi$ adds pointmaps, as one more stream that the model observes and forecasts.

\paragraph{Tactile tokens and expert.}
We freeze $f_\psi$, render a canvas for each of the 9 frames of a clip, and encode the canvases with the frozen Wan2.2 VAE, so tactile latents share the latent space of video. A 3D patch embedding gives 64 tokens per latent frame and 192 per clip, which share the temporal positions of the video tokens. The tactile tokens T enter the sequence as $[\mathrm{V} \,|\, \mathrm{D} \,|\, \mathrm{P} \,|\, \mathrm{T} \,|\, \mathrm{A}]$ and are processed by a dedicated MoT expert (30 layers, width 1024, 1.03B parameters) that shares joint attention with the video and action experts under flex-$\pi$'s attention mask, which treats T exactly like D and P. We initialize it from the tactile expert of N0-TWAM~\cite{neoteai2026n0twam}, pretrained on more than 30{,}000 hours of robot data, much of it with tactile readings, so 4DTac inherits a prior learned from sensors.

\paragraph{Joint training.}
The tactile stream is trained like video: the first latent frame is clean context, and the remaining two are denoised with flow matching,
\begin{equation}
  \mathcal{L} = \mathcal{L}_{\mathrm{FM}}^{\mathrm{video}} + \mathcal{L}_{\mathrm{FM}}^{\mathrm{action}} + \lambda_{T}\, \mathcal{L}_{\mathrm{FM}}^{\mathrm{tactile}}, \qquad \lambda_{T} = 1,
\end{equation}
where $\mathcal{L}_{\mathrm{FM}}^{\mathrm{video}}$ sums the RGB, DINOv3, and pointmap losses with unit weights, as in flex-$\pi$. The target is the frozen renderer's canvas, so the model learns to forecast the signal it receives at test time. The VAE, text, DINOv3, and pointmap encoders and the renderer stay frozen; all three experts are trained in full, as in flex-$\pi$.

\paragraph{Inference.}
\label{sec:method_inference}
At each policy step, pad poses come from forward kinematics, pad-frame tokens from live geometry (MoGe-3 on the camera images), and $c_t$ from the rollout prefix with the training function. The frozen renderer produces the current canvas, and all streams and the action chunk are denoised jointly in 4 flow-matching steps. We execute 4 of the 32 predicted actions on UniVTAC and 10 on LIBERO before re-planning; on the UR5, chunks run asynchronously with real-time chunking~\cite{black2025rtc}.

%% file: sec/4_experiment.tex
\section{Experiments}
\label{sec:exp}

Our experiments ask three questions. (i)~Does touch inferred from cameras help a policy that has no tactile sensor, in simulation (\cref{sec:exp_sim}) and on a real robot (\cref{sec:exp_real})? (ii)~Does a canvas computed from geometry carry the contact information that a real sensor gives a policy (\cref{sec:exp_vtam})? (iii)~Does the gain come from the touch signal or from the added expert, and which parts of 4DTac matter (\cref{sec:exp_ablation})? We add 4DTac to flex-$\pi$~\cite{yan2026flexpi} and Code-as-Policies~\cite{liang2023cap} and compare each with itself without 4DTac; 4DTac alone denotes flex-$\pi$ + 4DTac.

\subsection{Experimental Setup}
\label{sec:exp_setup}

\paragraph{Benchmarks.}
\textit{LIBERO}~\cite{liu2023libero} has four suites (Spatial, Object, Goal, Long) of 10 tasks; we train on 1{,}711 demonstrations and evaluate 50 fixed initial states per task. \textit{LIBERO-Plus}~\cite{fei2025liberoplus} perturbs LIBERO along seven dimensions, and we evaluate the LIBERO checkpoint on it zero-shot. \textit{UniVTAC}~\cite{chen2026univtac} simulates GelSight sensors in 8 tasks designed around touch; we train one checkpoint on 800 successful demonstrations (100 per task) and evaluate 100 new seeds per task. We score only episodes that reach the first policy command (780 and 786 of 800 for flex-$\pi$ without and with 4DTac), report the mean of per-task success rates, and test paired runs with an exact two-sided McNemar test on seeds valid for both (Appendix). No benchmark tactile reading enters 4DTac's inputs or losses.

\paragraph{Baselines.}
On LIBERO and LIBERO-Plus, we compare with VLA policies~\cite{black2024pi0,pertsch2025fast,pi2025pi05,kim2025openvlaoft,bu2025univla,cen2025worldvla} and world action models~\cite{zhang2026imagewam,chen2026abotm05,kim2026cosmospolicy,yan2026flexpi}. On UniVTAC, we compare with the benchmark's reference policies~\cite{zhao2023act,george2024vital,chen2026univtac}, TacForcing~\cite{zhou2026tacforcing}, and the tactile world action models TacDyn-WAM~\cite{wang2026tacdynwam} and N0-TWAM~\cite{neoteai2026n0twam}, all of which except ACT read the simulated sensor. On UniVTAC and the UR5, learned systems without 4DTac share our recipe and data; on UniVTAC, Code-as-Policies without 4DTac reads fixed contact defaults. Each pair thus differs only by 4DTac (for flex-$\pi$, the renderer and the N0-TWAM-initialized expert). All other simulation results are quoted from the original papers.

\paragraph{Implementation details.}
On flex-$\pi$, 4DTac adds the 1.9\,M-parameter renderer and a 1.03\,B tactile expert (5\,B video and 1\,B action experts; \cref{sec:method}). Code-as-Policies runs per-task code controllers on contact quantities, such as plug offset, that 4DTac infers from images with an estimator instead of the renderer (Appendix). On UniVTAC and LIBERO, we train for 5{,}000 steps with batch size 384 on 8 GPUs (details in the Appendix).

\subsection{Simulation Experiments}
\label{sec:exp_sim}

\begin{table}[t]
  \centering
  \caption{\textbf{Evaluation on LIBERO.} Success rate (\%, $\uparrow$) on the four LIBERO suites. Baseline numbers are taken from the original papers; $\pi_{0.5}$ is from its official openpi release and $\pi_0$ as reported by OpenVLA-OFT~\cite{kim2025openvlaoft}. flex-$\pi$: the checkpoint 4DTac starts from (joint generation).}
  \label{tab:libero}
  \resizebox{\linewidth}{!}{%
  \begin{tabular}{lccccc}
    \toprule
    Method & Spatial & Object & Goal & Long & Avg. \\
    \midrule
    \multicolumn{6}{l}{\textit{VLA policies}} \\
    $\pi_0$~\cite{black2024pi0}            & 96.8 & 98.8 & 95.8 & 85.2 & 94.2 \\
    $\pi_{0.5}$~\cite{pi2025pi05}          & 98.8 & 98.2 & 98.0 & 92.4 & 96.9 \\
    OpenVLA-OFT~\cite{kim2025openvlaoft}   & 97.6 & 98.4 & 97.9 & 94.5 & 97.1 \\
    \midrule
    \multicolumn{6}{l}{\textit{World action models}} \\
    ImageWAM~\cite{zhang2026imagewam}             & 97.2 & 99.2 & 98.8 & 98.4 & 98.4 \\
    Cosmos-Policy~\cite{kim2026cosmospolicy}      & 98.1 & 100.0 & 98.2 & 97.6 & 98.5 \\
    flex-$\pi$~\cite{yan2026flexpi}               & 99.6 & 99.8 & 98.6 & 96.0 & 98.5 \\
    \midrule
    \textbf{flex-$\pi$ + 4DTac (ours)} & 99.0 & 99.8 & 99.2 & 96.8 & 98.7 \\
    \bottomrule
  \end{tabular}}
\end{table}

\paragraph{Is 4DTac competitive on general manipulation?}
LIBERO is not designed around touch. 4DTac reaches 98.7\% on average (\cref{tab:libero}), above every listed VLA policy and world action model, though not on every suite. Being unpaired, this comparison shows that 4DTac stays competitive, not that touch causes the margin.

\begin{table*}[t]
  \centering
  \caption{\textbf{Evaluation on LIBERO-Plus.} Success rate (\%, $\uparrow$) under seven perturbations; \textit{Original} is unperturbed LIBERO, and \textit{Total} covers all 10{,}030 perturbed tasks. All models are trained only on LIBERO. Baselines are from the LIBERO-Plus leaderboard~\cite{fei2025liberoplus} or the original papers. $^*$From \cref{tab:libero}. For 4DTac, Noise does not reach the MoGe-3 input of the renderer (Appendix).}
  \label{tab:liberoplus}
  \setlength{\tabcolsep}{5pt}
  \footnotesize
  \begin{tabular}{lccccccccc}
    \toprule
    Method & Original & Camera & Robot & Language & Light & Background & Noise & Layout & Total \\
    \midrule
    WorldVLA~\cite{cen2025worldvla}          & 79.1 & 0.1  & 27.9 & 41.6 & 43.7 & 17.1 & 10.9 & 38.0 & 25.0 \\
    UniVLA (Bu~\etal)~\cite{bu2025univla}    & 95.2 & 1.8  & 46.2 & 69.6 & 69.0 & 81.0 & 21.2 & 31.9 & 42.9 \\
    $\pi_0$~\cite{black2024pi0}              & 94.2 & 13.8 & 6.0  & 58.8 & 85.0 & 81.4 & 79.0 & 68.9 & 53.6 \\
    $\pi_0$-FAST~\cite{pertsch2025fast}      & 85.5 & 65.1 & 21.6 & 61.0 & 73.2 & 73.2 & 74.4 & 68.8 & 61.6 \\
    OpenVLA-OFT~\cite{kim2025openvlaoft}     & 97.1 & 56.4 & 31.9 & 79.5 & 88.7 & 93.3 & 75.8 & 74.2 & 69.6 \\
    \midrule
    \multicolumn{10}{l}{\textit{World action models}} \\
    ImageWAM~\cite{zhang2026imagewam}        & 98.4 & 80.8 & 50.3 & 91.4 & 98.1 & 85.5 & 93.8 & 80.5 & 83.1 \\
    ABot-M0.5~\cite{chen2026abotm05}         & 99.4 & 70.5 & 87.4 & 88.6 & 94.0 & 89.7 & 75.5 & 85.2 & 83.4 \\
    flex-$\pi$~\cite{yan2026flexpi}          & 98.5$^*$ & 89.1 & 72.7 & 84.5 & 94.6 & 96.3 & 98.9 & 87.3 & 88.6 \\
    \midrule
    \textbf{flex-$\pi$ + 4DTac (ours)} & 98.7$^*$ & 91.7 & 75.0 & 96.7 & 99.8 & 99.0 & 99.4 & 88.3 & 92.3 \\
    \bottomrule
  \end{tabular}
\end{table*}

\paragraph{Robustness on LIBERO-Plus.}
Strong LIBERO policies are brittle on LIBERO-Plus (\cref{tab:liberoplus}), as UniVLA and $\pi_0$ fall to 1.8\% and 13.8\% under camera shifts. Zero-shot, 4DTac reaches 92.3\% over all 10{,}030 perturbed tasks, against 69.6\% for OpenVLA-OFT, and keeps 91.7\% under camera shifts (65.1\% for the best VLA). These models differ in more than touch, so we add a same-backbone pair on a second WAM. Post-trained with weight interpolation and an instruction-contrastive loss, Phoenix-MWA~\cite{openphoenix2026phoenix} + 4DTac reaches 99.1\% on LIBERO and 95.5\% on all 10{,}030 LIBERO-Plus variants (95.0\% without test-time instruction normalization). Against the same fine-tuning without 4DTac, the difference is $+0.34$ points overall ($p=0.069$) and $+1.52$ on a contact-rich subset fixed in advance ($p=0.0014$; Appendix), so a significant gain appears only where contact matters most.

\begin{table*}[t]
  \centering
  \caption{\textbf{Evaluation on UniVTAC.} Success rate (\%, $\uparrow$) over 100 seeds per task, excluding environment failures before the first action. \textit{Tactile input}: the signal at test time. Published numbers are from the original papers; TacForcing omits two tasks. Paired WAM rows share recipe, seeds, and one checkpoint for all tasks; methods we run use a 27.9\,mm grasp threshold on four tasks (Appendix). $^\ddagger$Our re-evaluation. $^\dagger$Programmatic, not learned; without 4DTac: fixed contact defaults, on seeds valid for both (Appendix).}
  \label{tab:univtac}
  \vspace{1mm}
  \resizebox{\textwidth}{!}{%
  \begin{tabular}{llccccccccc}
    \toprule
    Method & Tactile input & \shortstack{Lift\\Bottle} & \shortstack{Pull-out\\Key} & \shortstack{Lift\\Can} & \shortstack{Put Bottle\\in Shelf} & \shortstack{Insert\\Hole} & \shortstack{Insert\\HDMI} & \shortstack{Insert\\Tube} & \shortstack{Grasp\\Classify} & Avg. \\
    \midrule
    \multicolumn{11}{l}{\textit{Trained on UniVTAC demonstrations}} \\
    ACT~\cite{zhao2023act}                       & None             & 42.0 & 28.0 & 20.0 & 28.0 & 19.0 & 15.0 & 45.0 & 50.0  & 30.9 \\
    VITaL~\cite{george2024vital}                 & Sim.\ sensor & 72.0 & 47.0 & 8.0  & 32.0 & 25.0 & 6.0  & 34.0 & 100.0 & 40.5 \\
    ACT + UniVTAC encoder~\cite{chen2026univtac} & Sim.\ sensor & 71.0 & 46.0 & 29.0 & 31.0 & 24.0 & 28.0 & 56.0 & 99.0  & 48.0 \\
    TacForcing~\cite{zhou2026tacforcing}         & Sim.\ sensor & 90.0 & 48.0 & 63.0 & 43.0 & 69.0 & --   & 79.0 & --    & -- \\
    TacDyn-WAM~\cite{wang2026tacdynwam}          & Sim.\ sensor & 97.0 & 97.0 & 87.0 & 72.0 & 91.0 & 12.0 & 97.0 & 99.0  & 81.5 \\
    \midrule
    \multicolumn{11}{l}{\textit{Pretrained on large-scale visuo-tactile data}} \\
    N0-TWAM~\cite{neoteai2026n0twam}             & Sim.\ sensor & 58.0 & 79.0 & 93.0 & 87.0 & 99.0 & 68.0 & 98.0 & 94.0  & 84.5 \\
    N0-TWAM, released multi-task model$^\ddagger$ & Sim.\ sensor & 86.0 & 94.0 & 45.5 & 65.3 & 99.0 & 33.0 & 100.0 & 70.0 & 74.1 \\
    \midrule
    \multicolumn{11}{l}{\textit{Without and with 4DTac (no tactile sensor)}} \\
    flex-$\pi$~\cite{yan2026flexpi}              & None             & 83.8 & 99.0 & 93.0 & 11.1 & 93.8 & 51.0 & 100.0 & 98.8 & 78.8 \\
    \textbf{flex-$\pi$ + 4DTac (ours)}           & Rendered         & 88.0 & 99.0 & 98.0 & 30.0 & 99.0 & 54.0 & 100.0 & 94.3 & 82.8 \\
    \addlinespace[2pt]
    Code-as-Policies~\cite{liang2023cap}$^\dagger$ & None           & 100.0 & 100.0 & 32.7 & 94.0 & 40.2 & 2.0 & 100.0 & 43.2 & 64.0 \\
    \textbf{Code-as-Policies + 4DTac (ours)}$^\dagger$ & 4DTac contact & 100.0 & 100.0 & 99.0 & 94.0 & 98.9 & 87.0 & 100.0 & 100.0 & 97.4 \\
    \bottomrule
  \end{tabular}}
\end{table*}

\paragraph{Does rendered touch help without a sensor?}
UniVTAC's tasks are designed around touch, and most of its policies read a simulated sensor (\cref{tab:univtac}). With no sensor, adding 4DTac raises flex-$\pi$ from 78.8\% to 82.8\% ($p=0.0004$), mostly on Put Bottle in Shelf (11.1\% to 30.0\%), while Grasp Classify drops (98.8\% to 94.3\%). With one checkpoint for all tasks, flex-$\pi$ + 4DTac exceeds the published policies in \cref{tab:univtac} trained on the benchmark's demonstrations, including the sensor-reading TacDyn-WAM (81.5\%, one policy per task). N0-TWAM, which reads the sensor, pretrains on over 30{,}000 hours, and trains one model per task, reports 84.5\%; its released multi-task model gets 74.1\% in our protocol. Code-as-Policies adds no policy capacity, so its gain isolates the contact quantities: its code controllers rise from 64.0\% with fixed contact defaults to 97.4\% with the quantities 4DTac infers, and the gain falls on four of the five tasks whose controllers read them, such as Insert HDMI (2.0\% to 87.0\%). We do not rank it against learned policies. In both systems, touch inferred from cameras helps a sensor-free policy; \cref{sec:exp_ablation} tests how much of the flex-$\pi$ gain comes from the signal rather than its expert.

\subsection{Rendered Touch on Real Tactile Data}
\label{sec:exp_vtam}

\begin{figure*}[t]
  \centering
  \includegraphics[height=0.172\textwidth]{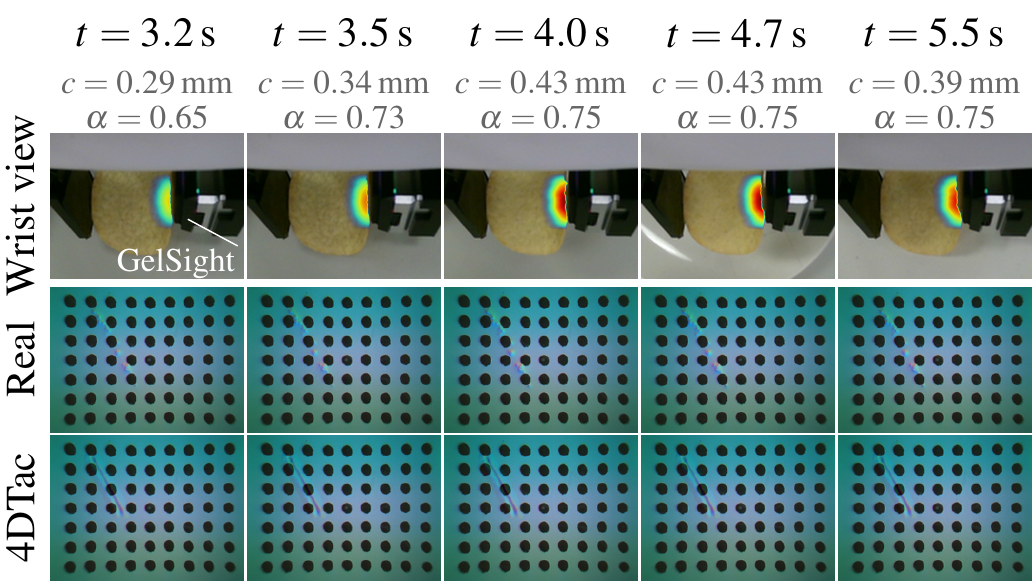}\hfill
  \includegraphics[height=0.172\textwidth]{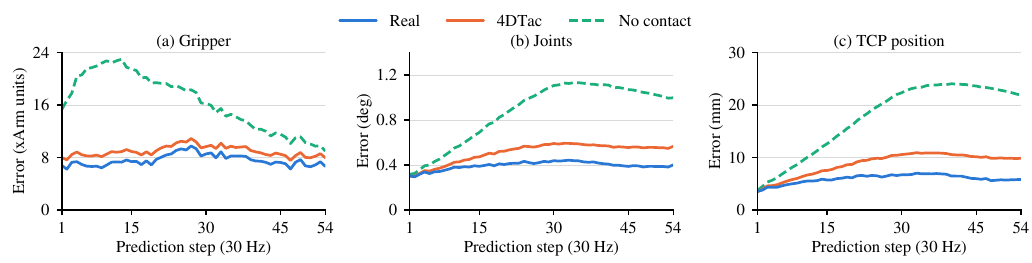}
  \caption{\textbf{Rendered touch on the VTAM chip dataset.} Left: wrist view (heat: chip contact at the GelSight pad, scaled by $c$), recorded GelSight frames (Real), and 4DTac's images from robot state alone, for one episode; $c$ is the finger's closure past contact (mm) and $\alpha$ the imprint strength (Appendix). Right: open-loop error of VTAM's (a)~gripper command, (b)~joint positions, and (c)~TCP position over its 54-step chunk (30\,Hz). Only VTAM's tactile input differs.}
  \label{fig:vtam}
\end{figure*}

If touch is largely geometry, a policy trained on a real sensor should read rendered touch much as it reads the sensor. We test this by replacing the real tactile stream of VTAM~\cite{yuan2026vtam}, a visuo-tactile WAM trained on real robot data, and evaluating its released checkpoint open-loop on its \textit{chip} dataset, where an xArm6 with a GelSight Mini fingertip sensor places a fragile potato chip on a plate. Without object geometry, we build the canvas from robot state alone, with the gripper closure determining when and how deeply a fixed chip shape presses into the pad, and draw it as a GelSight-style image with an image model trained only on simulated UniVTAC data, over one real no-contact frame per episode (\cref{fig:vtam}, left). We compare the recorded readings (\textit{Real}), our images (\textit{4DTac}), and that frame alone (\textit{No contact}), which lacks only the rendered contact. The chunks come from VTAM's training data, so this tests substitution, not generalization.

For all three outputs and most of the chunk, the error with 4DTac stays far closer to Real than to No contact (\cref{fig:vtam}, right), whose errors grow with the horizon in joints and TCP; a gap to Real remains, most visibly in TCP position. Since 4DTac and No contact differ only in the rendered contact, and VTAM never saw rendered images, that contact carries much of the timing and depth that VTAM reads from its sensor.

\subsection{Real-World Experiments}
\label{sec:exp_real}

\paragraph{Closed-loop setup.}
We deploy on a UR5 (CB3) with a Robotiq 2F-85 gripper, a wrist and a third-person Intel RealSense D435if camera, and no tactile sensor. Only color is used: MoGe-3~\cite{kong2026moge3} predicts depth for pointmaps and the renderer, and every method receives the same $448\times512$ two-view image. Besides flex-$\pi$, we compare with two zero-shot generalists that map an image, the end-effector state, and an instruction to commands: RoboAPI~\cite{pokebot2026roboapi}, an embodied API served by the Poke-Aurora world action model, and Astra~\cite{yang2026tactalent}, a multimodal language model with camera calibration and read-only geometry tools.

\paragraph{Zero-shot sim-to-real transfer.}
No real-robot demonstration is used. In a MuJoCo~\cite{todorov2012mujoco} digital twin of the cell, a scripted expert with privileged object poses generates 2{,}500 successful demonstrations with randomized object layouts. 4DTac and flex-$\pi$ fine-tune the same flex-$\pi$ LIBERO checkpoint on this data (5{,}000 steps, batch size 384) and run on the real robot without further training.

\begin{figure*}[t]
  \centering
  \includegraphics[width=\textwidth]{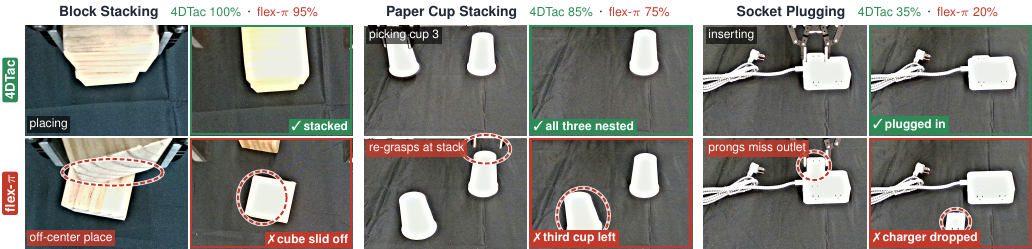}
  \caption{\textbf{Real-robot rollouts without a tactile sensor.} Contact moment and final state of a successful 4DTac trial (top) and a failed flex-$\pi$ trial (bottom) per task; headers give success over 20 trials (\cref{tab:real}). Dashed ellipses mark where flex-$\pi$ fails.}
  \label{fig:real_qual}
\end{figure*}

\paragraph{Tasks and protocol.}
\textit{Block Stacking} places a 48\,mm cube on another; \textit{Paper Cup Stacking} nests three upside-down paper cups, whose thin walls crush under excess grip; \textit{Socket Plugging} picks up a charger lying on its side, reorients it, and inserts it into a power strip. A trial succeeds if the final state is reached, released, and stable for 3\,s; each method runs 20 trials per task, judged on site.

\begin{table}[t]
  \centering
  \caption{\textbf{Real-world evaluation on a UR5 arm.} Success rate (\%, $\uparrow$) over 20 trials per task. 4DTac and flex-$\pi$ are trained only on digital-twin demonstrations.}
  \label{tab:real}
  \resizebox{\linewidth}{!}{%
  \begin{tabular}{lcccc}
    \toprule
    Method & Block Stacking & Paper Cup Stacking & Socket Plugging & Avg. \\
    \midrule
    RoboAPI~\cite{pokebot2026roboapi} & 0   & 0  & 0  & 0.0 \\
    Astra~\cite{yang2026tactalent}      & 85  & 65 & 0  & 50.0 \\
    flex-$\pi$~\cite{yan2026flexpi}          & 95  & 75 & 20 & 63.3 \\
    \textbf{flex-$\pi$ + 4DTac (ours)} & \textbf{100} & \textbf{85} & \textbf{35} & \textbf{73.3} \\
    \midrule
    \textbf{Code-as-Policies~\cite{liang2023cap} + 4DTac (ours)} & 100 & 95 & 90 & 95.0 \\
    \bottomrule
  \end{tabular}}
\end{table}

\paragraph{Does rendered touch transfer to a real robot?}
As shown in \cref{tab:real}, adding 4DTac raises flex-$\pi$ from 63.3\% to 73.3\% with the same data and schedule and improves every task, by 1, 2, and 3 of 20 trials; pooled, 44 vs.\ 38 of 60 is not significant on its own (Appendix). The flex-$\pi$ failures in \cref{fig:real_qual} arise at contact: an off-center release, re-grasps at the stack instead of picking the third cup, and prongs that miss the outlet. RoboAPI, documented only for its fisheye wrist camera~\cite{pokebot2026roboapidocs}, fails all tasks; Astra stacks but never inserts the plug. With contact quantities that 4DTac infers from the UR5's cameras, Code-as-Policies + 4DTac reaches 100\%, 95\%, and 90\% (no run without 4DTac). flex-$\pi$ + 4DTac thus transfers from the twin to a robot without tactile hardware, with a consistent but small gain.

\subsection{Ablation Study}
\label{sec:exp_ablation}

\begin{table}[t]
  \centering
  \caption{\textbf{Ablation on UniVTAC.} Success rate (\%, $\uparrow$) on the seeds of \cref{tab:univtac}, one training run per row; $p$ (exact paired McNemar) is relative to the full model.}
  \label{tab:ablation}
  \resizebox{\linewidth}{!}{%
  \begin{tabular}{llcc}
    \toprule
    Component & Variant & Success & $p$ \\
    \midrule
    Canvas content  & Contact only (shear held at zero)        & 82.0 & 0.45 \\
    \midrule
    Tactile expert  & flex-$\pi$ style (inside the video expert) & 80.7 & 0.071 \\
    \midrule
    Role of tactile & Forecast target only                     & 80.4 & 0.035 \\
                    & Input only                               & 81.2 & 0.15 \\
    \midrule
    Touch source    & Simulated sensor readings                & 80.6 & 0.11 \\
                    & Predicted from camera images             & 80.5 & 0.063 \\
    \midrule
    \multicolumn{2}{l}{\textbf{4DTac (full)}: contact + shear; N0-TWAM expert; input and target} & \textbf{82.8} & -- \\
    \bottomrule
  \end{tabular}}
\end{table}

\paragraph{Which parts of 4DTac matter?}
Each row of \cref{tab:ablation} changes one part and is trained once; no single change beats the full model. \textit{Signal or capacity.} Over flex-$\pi$, 4DTac adds both a touch signal and a 1.03\,B expert initialized from tactile pretraining. The touch-source rows keep that expert and its initialization and change only the signal: touch predicted directly from camera images gives 80.5\%, and simulated GelSight readings 80.6\%. Neither is significantly above flex-$\pi$ ($p=0.135$, $0.068$), while rendered touch is ($p=0.0004$) and lies 2.2--2.3 points above both, though not significantly ($p=0.063$, $0.11$). The expert and its initialization thus give a significant gain only with rendered touch, and the sensor that the canvas imitates does no better. Conversely, rendered touch routed through the video expert (+1.3\,M parameters, no tactile pretraining) gives 80.7\% ($p=0.071$), so signal and expert each appear to account for part of the gain. \textit{Canvas.} Zeroing shear changes success from 82.8\% to 82.0\% ($p=0.45$) and $S$ from 0.578 to 0.568, consistent with shear being computed from the same penetration as $d$ (\cref{sec:method_canvas}). \textit{Role.} Withholding the current tactile frame gives 80.4\% ($p=0.035$, uncorrected) and dropping the forecast 81.2\% ($p=0.15$): touch helps as an input, whereas the benefit of forecasting it is not significant on its own.

%% file: sec/5_conclusion.tex
\section{Conclusion}
\label{sec:conclusion}

We presented 4DTac, which treats touch as 3D geometry: a canvas computed from meshes and poses supervises a renderer that infers touch from camera geometry and kinematics, and a tactile expert makes it a 4D modality. Without a tactile sensor, 4DTac improves flex-$\pi$ on UniVTAC and a UR5, and Code-as-Policies on UniVTAC. Training needs simulated meshes and poses, and the canvas omits friction and slip. Our evidence has limits: no run adds the N0-TWAM-initialized expert without touch, so capacity and initialization are controlled only by swapping the touch source; each configuration is trained once; forecasting touch is not significant on its own; the VTAM study is open-loop; and the real-robot gain is not significant at 20 trials per task.

%% file: sec/6_aistatement.tex
\section*{LLM Usage Statement}
\label{sec:ai}
 
We used Claude Opus 5.5 to help write and improve the paper. We also used it to help write some parts of the code under our guidance, including the per-task Code-as-Policies controllers. All research questions, method designs, core code, experiments, analyses, and conclusions are the authors’ own work. The authors take full responsibility for the content of the paper.

%% file: sec/X_suppl.tex
\clearpage
\appendix
\section{Appendix}
\label{sec:appendix}

\noindent\textbf{Contents}\par\smallskip
{\small
  \noindent\textbf{\makebox[2.6em][l]{\ref{sec:supp_exp}}\nameref{sec:supp_exp}}\dotfill\pageref{sec:supp_exp}\par
  \noindent\hspace*{1.2em}\makebox[3.6em][l]{\ref{sec:supp_univtac}}\nameref{sec:supp_univtac}\dotfill\pageref{sec:supp_univtac}\par
  \noindent\hspace*{1.2em}\makebox[3.6em][l]{\ref{sec:supp_libero}}\nameref{sec:supp_libero}\dotfill\pageref{sec:supp_libero}\par
  \noindent\hspace*{1.2em}\makebox[3.6em][l]{\ref{sec:supp_liberopro}}\nameref{sec:supp_liberopro}\dotfill\pageref{sec:supp_liberopro}\par
  \noindent\hspace*{1.2em}\makebox[3.6em][l]{\ref{sec:supp_vtam}}\nameref{sec:supp_vtam}\dotfill\pageref{sec:supp_vtam}\par
  \noindent\textbf{\makebox[2.6em][l]{\ref{sec:supp_real}}\nameref{sec:supp_real}}\dotfill\pageref{sec:supp_real}\par
  \noindent\hspace*{1.2em}\makebox[3.6em][l]{\ref{sec:supp_twin_build}}\nameref{sec:supp_twin_build}\dotfill\pageref{sec:supp_twin_build}\par
  \noindent\hspace*{1.2em}\makebox[3.6em][l]{\ref{sec:supp_twin_data}}\nameref{sec:supp_twin_data}\dotfill\pageref{sec:supp_twin_data}\par
  \noindent\hspace*{1.2em}\makebox[3.6em][l]{\ref{sec:supp_hparams}}\nameref{sec:supp_hparams}\dotfill\pageref{sec:supp_hparams}\par
  \noindent\hspace*{1.2em}\makebox[3.6em][l]{\ref{sec:supp_real_eval}}\nameref{sec:supp_real_eval}\dotfill\pageref{sec:supp_real_eval}\par
  \noindent\textbf{\makebox[2.6em][l]{\ref{sec:supp_figs}}\nameref{sec:supp_figs}}\dotfill\pageref{sec:supp_figs}\par
}
\medskip

This appendix gives the details behind the main paper. \Cref{sec:supp_exp} gives the shared training settings and, for each simulation benchmark (UniVTAC, LIBERO and LIBERO-Plus, LIBERO-Pro, and the VTAM chip dataset), its protocol, training configuration, and additional results. \Cref{sec:supp_real} describes the MuJoCo digital twin of our real cell, the dataset generated in it, the training configuration, and the real-robot setup and evaluation protocol for every method. \Cref{sec:supp_figs} collects the qualitative figures.

\subsection{Simulation Experiments}
\label{sec:supp_exp}

\paragraph{Shared settings.} Every Stage-2 run fine-tunes the released flex-$\pi$ LIBERO checkpoint~\cite{yan2026flexpi} for $5{,}000$ steps at batch size 384 with AdamW ($\beta=(0.9, 0.95)$, weight decay 0.01) in bf16 without EMA, on 8 H200 GPUs (about 18\,h per run). The tactile expert has 1.03\,B parameters and is initialized from N0-TWAM~\cite{neoteai2026n0twam}. A clip spans 33 steps: an action chunk of 32 and 9 RGB frames at stride 4. In the notation of \cref{sec:method_prelim}, training draws $\sigma = 1-\tau$ as $\sigma = s u / (1 + (s-1) u)$ with $u \sim \mathcal{U}(0,1)$, a shift $s = 6$ for the video, DINOv3, pointmap, and tactile streams and $s = 1$ for actions, and weights each sample by a timestep weight that peaks at $\sigma = 0.5$, as in flex-$\pi$; inference uses 4 flow-matching steps. Each renderer is trained for 20k steps at batch size 48 with AdamW, a peak learning rate of $3\times10^{-4}$, and cosine decay, on clips sampled like Stage~2 (about 2\,h on one GPU). The benchmark-specific settings are given in each subsection below.

\paragraph{Canvas and renderer.} Outside the contact region ($d > -0.9$), shear is 0 on UniVTAC, LIBERO, and the VTAM data, and $-1$ on the digital twin. The renderer's condition excludes motion- and time-derived terms such as closing speed: under scripted demonstrations they predict press depth on their own, so a renderer relying on them reports contact whenever the policy pauses. For scale, each wrist frame is normalized by its median radius, because monocular metric scale is unreliable when the camera is 10--30\,cm from the object. Rendering is needed because the imprint is not visible at deployment: on UniVTAC, a pad spans about 6.4 pixels in the head camera at roughly 1\,m and is occluded by the grasped object, and the wrist camera never sees the gripper.

\subsubsection{UniVTAC}
\label{sec:supp_univtac}

We evaluate seeds 1000000--1000099 per task with one checkpoint for all tasks. Episodes in which the environment errors or terminates before the first policy command (\eg, a simulator reset over 120\,s) are excluded from the denominator. On Insert Hole, Insert Tube, Insert HDMI, and Pull-out Key, all methods we run use a grasp threshold of 27.9\,mm instead of the released 27.5\,mm. \Cref{tab:supp_valid} lists the valid episodes per task; the canvas, expert, and role ablations have 797--800.

\paragraph{Training.} \Cref{tab:supp_cfg_univtac} lists the UniVTAC settings. All ablation variants use the configuration of the full model and change only the component they ablate. The 800 UniVTAC demonstrations are the first 100 successful episodes per task, collected from seed 0 upward (152{,}880 frames); the policy is trained on these 800 (with 1\% held out for validation), and the renderer on 720, holding out the last 10 of each task. No demonstration seed overlaps the evaluation seeds. The head-view window of the renderer spans $96\times96$ pixels.

\begin{table}[t]
  \centering
  \caption{\textbf{Training settings on UniVTAC}, in addition to the shared settings (\cref{sec:supp_exp}).}
  \label{tab:supp_cfg_univtac}
  \resizebox{\linewidth}{!}{%
  \begin{tabular}{ll}
    \toprule
    Setting & Value \\
    \midrule
    Schedule & warmup-stable-decay \\
    Peak LR (all parameters) & $5\times10^{-5}$ \\
    Demonstrations (policy / renderer) & 800 / 720 (+80 held out) \\
    Stream present / joint probability & 1.0 / 1.0 \\
    Actions executed per chunk & 4 of 32 \\
    Renderer head-view window & $96\times96$ pixels \\
    \bottomrule
  \end{tabular}}
\end{table}

\begin{table*}[t]
  \centering
  \caption{\textbf{Valid UniVTAC episodes per task} (of 100), \ie, episodes that reach the first policy command.}
  \label{tab:supp_valid}
  \resizebox{\textwidth}{!}{%
  \begin{tabular}{lccccccccc}
    \toprule
    Method & Lift Bottle & Pull-out Key & Lift Can & Put Bottle in Shelf & Insert Hole & Insert HDMI & Insert Tube & Grasp Classify & Total \\
    \midrule
    N0-TWAM, released multi-task model & 100 & 100 & 99 & 98 & 100 & 100 & 100 & 100 & 797 \\
    flex-$\pi$                         & 99 & 99 & 100 & 99 & 97 & 100 & 100 & 86 & 780 \\
    flex-$\pi$ + 4DTac                 & 100 & 100 & 100 & 100 & 99 & 100 & 100 & 87 & 786 \\
    Code-as-Policies + 4DTac           & 100 & 100 & 100 & 100 & 93 & 100 & 95 & 91 & 779 \\
    \bottomrule
  \end{tabular}}
\end{table*}

\paragraph{Statistics.} Avg.\ in \cref{tab:univtac} is the unweighted mean of the eight task success rates. Pooled over valid episodes, flex-$\pi$ and flex-$\pi$ + 4DTac reach 78.5\% (612/780) and 82.6\% (649/786); counting invalid episodes as failures gives 76.5\% and 81.1\%. Paired comparisons use an exact two-sided McNemar test on the seeds valid for both runs, which counts the episodes that only one run solves (\cref{tab:supp_paired}).

\begin{table}[t]
  \centering
  \caption{\textbf{Paired comparisons on UniVTAC.} Episodes solved only by A / only by B, on seeds valid for both, and the exact two-sided McNemar $p$. The lower rows are the ablations of \cref{tab:ablation}, compared with the full model and, for the touch-source rows, with flex-$\pi$.}
  \label{tab:supp_paired}
  \resizebox{\linewidth}{!}{%
  \begin{tabular}{llcc}
    \toprule
    A & B & Only A / only B & $p$ \\
    \midrule
    flex-$\pi$ + 4DTac & flex-$\pi$                  & 52 / 21  & 0.0004 \\
    \quad Put Bottle in Shelf only &                 & 24 / 6   & 0.0014 \\
    flex-$\pi$ + 4DTac & N0-TWAM (released)          & 130 / 65 & $3.8\times10^{-6}$ \\
    \midrule
    Contact only       & flex-$\pi$ + 4DTac          & 38 / 46  & 0.45 \\
    flex-$\pi$ style   & flex-$\pi$ + 4DTac          & 31 / 48  & 0.071 \\
    Forecast target only & flex-$\pi$ + 4DTac          & 31 / 51  & 0.035 \\
    Input only         & flex-$\pi$ + 4DTac          & 29 / 42  & 0.15 \\
    Simulated sensor readings & flex-$\pi$ + 4DTac   & 37 / 53  & 0.11 \\
    Predicted from camera images & flex-$\pi$ + 4DTac & 33 / 51  & 0.063 \\
    \midrule
    Simulated sensor readings & flex-$\pi$          & 47 / 30  & 0.068 \\
    Predicted from camera images & flex-$\pi$        & 45 / 31  & 0.135 \\
    \bottomrule
  \end{tabular}}
\end{table}

\paragraph{Comparison protocol.} Reported numbers of other methods are not always comparable with our single multi-task checkpoint. N0-TWAM's reported 84.5\% trains one model per task and uses absolute end-effector actions on the lifting tasks; its released multi-task weights reach 74.1\% under our protocol (\cref{tab:univtac}).

\paragraph{Code-as-Policies + 4DTac.}\label{sec:supp_cap} Each UniVTAC task has one code controller, written by an LLM coding agent against observe and command primitives and frozen before evaluation on all 800 episodes. The controllers read contact-critical quantities that a script cannot take from the image: the plug offset in the hand, the hole orientation, the can size, and the surface roughness. Following 4DTac's principle of privileged geometric supervision, these quantities are inferred from camera images by a frozen ResNet-18 with ridge-regression readouts fitted on simulator labels, and no policy is trained. The UR5 controllers are described in \cref{sec:supp_real_eval}.

Replacing the quantities with fixed defaults (the Code-as-Policies row of \cref{tab:univtac}) lowers UniVTAC success from 97.4\% to 64.0\% on seeds valid for both (\cref{tab:supp_cap}); Insert Tube is unaffected because its closed loop compensates, and Pull-out Key, Put Bottle in Shelf, and Lift Bottle do not use the quantities. Counting the 21 invalid episodes as failures gives 94.75\%.

\begin{table}[t]
  \centering
  \caption{\textbf{Code-as-Policies with and without inferred contact quantities} on UniVTAC (\%), on seeds valid for both.}
  \label{tab:supp_cap}
  \begin{tabular}{lcc}
    \toprule
    Task & Inferred & Fixed defaults \\
    \midrule
    Insert HDMI     & 87.0 & 2.0 \\
    Insert Hole     & 98.9 & 40.2 \\
    Grasp Classify  & 100  & 43.2 \\
    Lift Can        & 99.0 & 32.7 \\
    Insert Tube     & 100  & 100 \\
    \midrule
    All eight tasks (Avg.) & 97.4 & 64.0 \\
    \bottomrule
  \end{tabular}
\end{table}

\subsubsection{LIBERO and LIBERO-Plus}
\label{sec:supp_libero}

On LIBERO, the model is fine-tuned on all four suites at once, and each of the 40 tasks is evaluated on its 50 fixed initial states (2{,}000 episodes; flex-$\pi$ + 4DTac solves 1{,}974). On LIBERO-Plus, each of the 10{,}030 perturbed tasks is run once, and Total is the official task-count-weighted mean (Camera 1{,}599, Robot 1{,}550, Language 1{,}537, Light 1{,}142, Background 1{,}076, Noise 1{,}601, Layout 1{,}525 tasks). The Noise perturbation reaches the policy's images but not the MoGe-3 input of the renderer.

\paragraph{Training.} \Cref{tab:supp_cfg_libero} lists the LIBERO settings; the checkpoint evaluated on LIBERO is the one evaluated zero-shot on LIBERO-Plus. The renderer trains on 1{,}296 demonstrations and holds out 400 (the last 10 of each task), reading MoGe-3 geometry tokens.

\begin{table}[t]
  \centering
  \caption{\textbf{Training settings on LIBERO}, in addition to the shared settings (\cref{sec:supp_exp}).}
  \label{tab:supp_cfg_libero}
  \resizebox{\linewidth}{!}{%
  \begin{tabular}{ll}
    \toprule
    Setting & Value \\
    \midrule
    Schedule & cosine \\
    Peak LR (backbone / tactile) & $2\times10^{-5}$ / $1\times10^{-4}$ \\
    Demonstrations (policy / renderer) & 1{,}711, of which 15 are excluded for both models (\cref{sec:method_canvas}) / 1{,}296 (+400 held out) \\
    Stream present / joint probability & 0.5 / 0.5 \\
    Actions executed per chunk & 10 of 32 \\
    \bottomrule
  \end{tabular}}
\end{table}

\paragraph{Baseline sources.} On LIBERO, $\pi_{0.5}$ is from its official openpi release and $\pi_0$ as reported by OpenVLA-OFT~\cite{kim2025openvlaoft}; ImageWAM~\cite{zhang2026imagewam}, Cosmos-Policy~\cite{kim2026cosmospolicy}, and OpenVLA-OFT are from their papers; flex-$\pi$'s per-suite numbers are the full-joint row of its appendix~\cite{yan2026flexpi}. On LIBERO-Plus, the VLA rows and WorldVLA are from the LIBERO-Plus leaderboard~\cite{fei2025liberoplus}; ImageWAM (FLUX.2 4B) and ABot-M0.5~\cite{chen2026abotm05} are the zero-shot results of their papers; flex-$\pi$'s per-perturbation numbers are the full-joint row of its appendix, which its authors evaluate with a corrected instruction protocol. Running the released flex-$\pi$ checkpoint ourselves on a fixed subset of 400 tasks for each of the seven perturbations gives 88.5\%, against 88.6\% reported.

\paragraph{Phoenix-MWA + 4DTac.}\label{sec:supp_phoenix} To test 4DTac on a second world action model, we add it to Phoenix-MWA~\cite{openphoenix2026phoenix}, starting from its released LIBERO checkpoint, post-train only on the four standard LIBERO suites, and evaluate on LIBERO-Plus, which is not used for any gradient update. The tactile stream enters as a third MoT expert initialized from the N0-TWAM tactile expert, and its canvases come from the same frozen LIBERO renderer as on flex-$\pi$, reading MoGe-3 geometry; as on flex-$\pi$, touch is both an input and a forecast target. Tactile tokens interact with the other streams only in layers 7--22: there, actions and future video frames read all tactile tokens, future tactile frames read all video tokens, the first tactile and video frames attend to each other, and tactile tokens never read actions. \Cref{tab:supp_cfg_phoenix} lists the settings. The reported model adds an instruction-contrastive loss and interpolates the fine-tuned weights with the released checkpoint (WiSE-FT): $\theta = 0.75\,\theta_\text{released} + 0.25\,\theta_\text{fine-tuned}$ for every shared parameter, with the tactile expert taken from the fine-tuned model.

\paragraph{Paired comparison.} The paired control of the main paper is the same fine-tuning without 4DTac. To isolate the tactile stream, both arms of this pair leave out the instruction-contrastive loss, which only the reported model uses, and both are interpolated with the same $\alpha=0.75$, so the interpolation weight cannot account for the paired difference. The control has no tactile expert and otherwise uses the same data, schedule, seed, and evaluation; both arms use the original LIBERO-Plus instructions and run on the same L40S nodes, one episode per variant. \Cref{tab:supp_phoenix} reports exact two-sided McNemar tests on the 10{,}030 paired variants and on a contact-rich subset. The subset contains every variant, across all seven perturbation dimensions, of the nine base tasks whose success requires interacting with an articulated or constrained object: opening or closing a drawer or microwave, turning on a stove, pushing a plate, or placing into a rack or a caddy compartment (five LIBERO-Goal and four LIBERO-10 tasks, 2{,}496 variants). Membership is decided by a keyword rule on the task name (\texttt{open\_}, \texttt{close\_it}, \texttt{turn\_on}, \texttt{push\_}, \texttt{on\_the\_rack}, \texttt{compartment}), which was fixed before any per-task comparison was computed and not changed afterwards.

\begin{table}[t]
  \centering
  \caption{\textbf{Phoenix-MWA + 4DTac post-training on LIBERO.} The paired control is identical except that it has no tactile stream, a single learning-rate group, and no instruction-contrastive loss.}
  \label{tab:supp_cfg_phoenix}
  \resizebox{\linewidth}{!}{%
  \begin{tabular}{ll}
    \toprule
    Setting & Value \\
    \midrule
    Initialization & released Phoenix-MWA LIBERO checkpoint; tactile expert from N0-TWAM \\
    Demonstrations & 1{,}657 (LIBERO episodes matched to the tactile cache) \\
    Steps $\times$ batch & $5{,}000\times384$ \\
    Optimizer & AdamW, $\beta=(0.9, 0.95)$, weight decay 0.01, gradient clip 1.0 \\
    Peak LR (Phoenix-MWA / tactile) & $2\times10^{-5}$ / $1\times10^{-4}$ \\
    Schedule & 250-step warm-up, cosine decay to 1\% of peak \\
    Precision, EMA & bf16, no EMA \\
    Hardware & 8 H200 (about 6\,h) \\
    Instruction-contrastive loss & weight 0.02, ramped over 1{,}000 steps; $\mathrm{relu}(\log 2 - (\log L_w - \log L_r))$ \\
    WiSE-FT & $\alpha=0.75$, from $\{0.25, 0.5, 0.75\}$ on 408 LIBERO-Plus variants (4\%); shared by both paired arms \\
    Inference & 10 flow steps, 10 actions per chunk, renderer at every replan \\
    \bottomrule
  \end{tabular}}
\end{table}

\begin{table}[t]
  \centering
  \caption{\textbf{Phoenix-MWA on LIBERO-Plus.} Total over all 10{,}030 perturbed tasks (\%). $^\P$As reported in \cref{sec:exp_sim}. Paired rows: + 4DTac vs.\ without, both without the instruction-contrastive loss, original instructions; solved only with / only without 4DTac and the exact McNemar $p$.}
  \label{tab:supp_phoenix}
  \resizebox{\linewidth}{!}{%
  \begin{tabular}{lcc}
    \toprule
    Model & LIBERO & LIBERO-Plus \\
    \midrule
    Phoenix-MWA, reported~\cite{openphoenix2026phoenix}    & --    & 94.63 \\
    Phoenix-MWA, released checkpoint (our run)              & --    & 94.50 \\
    Phoenix-MWA + 4DTac$^\P$                                 & 99.05 & 95.53 \\
    \midrule
    \multicolumn{3}{l}{\textit{Paired difference, + 4DTac vs.\ without}} \\
    All 10{,}030 tasks                                       & \multicolumn{2}{c}{$+0.34$ (182 / 148, $p=0.069$)} \\
    Contact-rich subset (2{,}496 tasks)                      & \multicolumn{2}{c}{$+1.52$ (87 / 49, $p=0.0014$)} \\
    \bottomrule
  \end{tabular}}
\end{table}

\subsubsection{LIBERO-Pro}
\label{sec:supp_liberopro}

LIBERO-Pro~\cite{zhou2025liberopro} perturbs LIBERO to separate generalization from memorization. We follow the protocol of Phoenix-MWA: Object, Position, Semantic, and Task perturbations on each of the four suites (16 cells), 10 tasks and 50 episodes per cell (8{,}000 episodes), with the original instructions. \Cref{tab:supp_liberopro} reports the Phoenix-MWA line. Phoenix-MWA + 4DTac is $+0.84$ points above the released checkpoint run under the same protocol (260 / 193 episodes solved only by one model, exact McNemar $p=0.002$).

\begin{table}[t]
  \centering
  \caption{\textbf{LIBERO-Pro} (\%, mean over 8{,}000 episodes under the Phoenix-MWA protocol). $^\S$A separate post-training run from the LIBERO-Plus model of \cref{tab:supp_phoenix}.}
  \label{tab:supp_liberopro}
  \begin{tabular}{lc}
    \toprule
    Model & Mean \\
    \midrule
    Phoenix-MWA, reported~\cite{openphoenix2026phoenix}  & 66.48 \\
    Phoenix-MWA, released checkpoint (our run)           & 66.50 \\
    Phoenix-MWA + 4DTac$^\S$                             & 67.34 \\
    \bottomrule
  \end{tabular}
\end{table}

\subsubsection{VTAM chip dataset}
\label{sec:supp_vtam}

The closure past contact $c$ (mm) is how far a finger moves inward after it reaches the chip, computed from the gripper command $g$ alone: $c(t)=\max(0,\,y(g_\text{knee})-y(g(t)))$, where $y(g)$ models the position of one finger and the knee is the first frame whose command is more than 60 below its maximum and tightens by less than 12 units over the next 10 frames. The rendered imprint is blended onto the no-contact reference frame as reference $+\,\alpha\,$(rendered $-$ reference), with $\alpha=0.75\,(1-0.36\,e^{-n/6})$, where $n\ge 0$ is the number of frames since the knee (press onset). The imprint thus fades in from $\alpha=0.48$ at onset to $0.75$ within about 20 frames (${\approx}0.7$\,s at 30\,Hz), mimicking how a real gel imprint strengthens as the press settles. The GelSight renderer upsamples the canvas to $240\times320$, uses the episode's real no-contact frame as the background, warps markers by a learned $2\times2$ shear gain, and adds contact shading with a small CNN; it is trained only on simulated UniVTAC GelSight data. VTAM reads images at $192\times256$ with memory frames $t-90$, $t-60$, $t-30$, $t$; all other configuration is byte-identical to the official release.

\subsection{Real-World Experiments}
\label{sec:supp_real}

\subsubsection{Digital Twin}
\label{sec:supp_twin_build}

The real-robot policies are trained only on demonstrations generated in a MuJoCo~\cite{todorov2012mujoco} digital twin of our cell (\cref{fig:supp_twin}). The twin reproduces the cell's geometry and camera images; no physical parameter is identified on the real robot, so transfer relies on matched geometry and cameras. \Cref{tab:supp_twin_sim,tab:supp_twin_objects} list the settings.

\paragraph{Robot and gripper.} The UR5 (CB3) uses the visual and collision meshes, nominal kinematics, link masses, and inertias of the official Universal Robots ROS~2 description, assembled into MJCF; the upstream inertias are cylinder approximations. The arm's reference pose was recorded on the real robot, and the flange is corrected to match it at that pose. Each joint is driven by a simulated position servo (\cref{tab:supp_twin_sim}). The Robotiq 2F-85 is the MuJoCo Menagerie model~\cite{menagerie2022github}, with its linkage, coupled drive, and two box pads per finger (about $22\times37.5$\,mm of contact area). Policies command the gripper as an open fraction $g\in[0,1]$, mapped to the $0$--$255$ actuator register as $255(1-g)$.

\paragraph{Cameras.} The wrist and fixed Intel RealSense D435if cameras are placed at the poses and intrinsics of the real cameras. For the extrinsics, the robot moves a ChArUco board through 20 poses at which both cameras see it, and the 20 image pairs with the corresponding TCP poses are calibrated with OpenCV. The wrist camera additionally receives a single-image registration correction against the metal fingertip edges. The wrist mount is the CAD model of the real mount. Both views are cropped from $1280\times720$ to a $720\times720$ square centered on the calibrated principal point and resized to $512\times512$ ($f_x = 644.04$, $f_y = 643.77$ for the fixed camera; $f_x = 648.80$, $f_y = 648.62$ for the wrist camera; $c_x = c_y = 256$), on the robot and in the twin alike, and tiled into the same $448\times512$ two-view observation for every method. The camera housings are adapted from the Menagerie D435i model.

\paragraph{Table and appearance.} The table ($1.524\times0.747\times0.724$\,m, measured) is a fixed collision box placed from measured distances to the robot pedestal and the camera stand; its height in the robot base frame ($-0.1878$\,m) is fitted by triangulating features in the calibrated images. The tablecloth is a photo texture on rigid visual geometry, and lighting is fixed and diffuse.

\paragraph{Objects.} All objects are built by our own scripts from measured dimensions and photographs; none comes from a third-party object dataset (\cref{tab:supp_twin_objects}). The two wooden cubes share one asset and are rigid. The power strip is a fixed rigid body with modeled openings, guide walls, and stops, so the collision geometry does not close the sockets; the charger is a free rigid body whose prong pitch follows a standard US plug drawing. Each paper cup is an open, hollow shell of 193 vertices and 352 triangles simulated as a 2D elastic flex, so it bends and recovers under the grip.

\paragraph{Simulation.} Physics runs at 500\,Hz (time step 2\,ms), and demonstrations and policy actions run at 20\,Hz. Block Stacking and Socket Plugging use the implicit-fast integrator with the Newton solver; Paper Cup Stacking uses the discrete integrator with the CG solver and more iterations to resolve contacts with the cup shells (\cref{tab:supp_twin_sim}).

\begin{table}[t]
  \centering
  \caption{\textbf{Digital-twin simulation settings} (MuJoCo 3.17.0).}
  \label{tab:supp_twin_sim}
  \resizebox{\linewidth}{!}{%
  \begin{tabular}{ll}
    \toprule
    Setting & Value \\
    \midrule
    Physics step / control rate & 2\,ms (500\,Hz) / 20\,Hz \\
    Integrator, solver, iterations & implicit-fast, Newton, 80 (blocks, socket) \\
                                    & discrete, CG, 4{,}000 (cups) \\
    Friction cone & elliptic \\
    Default \texttt{solref} / \texttt{solimp} & $[0.008, 1]$ / $[0.95, 0.99, 0.001]$ \\
    \midrule
    UR5 servo $k_p$ / $k_v$ & 1600 / 100 (base, shoulder, elbow); 350 / 20 (wrists) \\
    UR5 joint damping / armature & 2 / 0.08 (base, shoulder, elbow); 0.25 / 0.015 (wrists) \\
    UR5 torque limits & $\pm150$\,N\,m (base, shoulder, elbow); $\pm28$\,N\,m (wrists) \\
    2F-85 drive range, damping, armature & 0--0.8\,rad, 0.1, 0.005 \\
    2F-85 pad friction / \texttt{solref} & 0.7 and 0.6 (two pads per finger) / $[0.004, 1]$ \\
    \bottomrule
  \end{tabular}}
\end{table}

\begin{table}[t]
  \centering
  \caption{\textbf{Task objects in the twin.} Dimensions are measured. Friction lists sliding, torsional, and rolling coefficients.}
  \label{tab:supp_twin_objects}
  \resizebox{\linewidth}{!}{%
  \begin{tabular}{llll}
    \toprule
     & Wooden cube ($\times2$) & Charger / power strip & Paper cup ($\times3$) \\
    \midrule
    Model        & rigid box & rigid (strip fixed) & elastic flex shell \\
    Size (mm)    & $48.26^3$ & $42\times41\times26$, prongs 16 / $114\times95\times40$ & rim 89, base 58, height 106, wall 1.5 \\
    Mass         & 61.8\,g & 75\,g (charger) & 12\,g \\
    Friction     & $[0.65, 0.005, 10^{-4}]$ & $[0.8, 0.01, 0.001]$ & $[0.6, 0.005, 10^{-4}]$ \\
    Material     & -- & -- & $E = 50$\,MPa, $\nu = 0.3$, damping 0.002\,s \\
    \bottomrule
  \end{tabular}}
\end{table}

\subsubsection{Dataset Generation}
\label{sec:supp_twin_data}

\paragraph{Scripted expert.} For each episode we sample a layout, run a closed-loop scripted expert that knows the exact object poses, check the task's success rule, and render both cameras. An episode starts at the capture pose with the gripper open and ends with a 3\,s hold. Only successful episodes are kept: all Paper Cup Stacking and Block Stacking attempts succeed, and Socket Plugging keeps 1{,}000 of 1{,}040, where the failures are prongs that do not align with the outlet. \Cref{tab:supp_twin_tasks} lists the expert, the randomization, and the success rule per task, and \cref{fig:supp_twin_samples} shows sample episodes.

\paragraph{Layouts.} Every object is fully visible in both $512\times512$ views at the first frame, with a 12-pixel margin and clear of the gripper's own image. Lighting, textures, and cameras are fixed; only object layouts are randomized.

\paragraph{Dataset.} The dataset has 2{,}500 demonstrations and 1{,}127{,}968 frames at 20\,Hz with two $512\times512$ RGB views: 1{,}000 Socket Plugging (42.8\% of frames, median 23.9\,s), 1{,}000 Paper Cup Stacking (44.2\%, 25.0\,s), and 500 Block Stacking (13.0\%, 14.7\,s). Each task uses one instruction: ``pick up the charger and plug it into the power strip'', ``stack the white paper cups together'', and ``pick up one cube and place it on the other cube''. The state has 8 dimensions: the pinch-point position, the rotation vector of the pinch frame, and the measured gripper opening, offset so that the capture pose maps onto the mean pose of the LIBERO data the base model was trained on. An action is the change of the commanded pinch pose per 50\,ms step (1.0 corresponds to 0.05\,m or 0.5\,rad, clipped to $\pm1$) and the commanded open fraction $g\in[0,1]$.

\paragraph{Depth and touch.} Policies read depth only from MoGe-3~\cite{kong2026moge3} (ViT-G, applied to the stored RGB), never from the simulator, so the training depth carries the same errors as on the robot; MoGe-3 is not rescaled. The pseudo-tactile canvas is computed from the twin's exact geometry as in \cref{sec:method_canvas}, with shear $-1$ outside contact (\cref{sec:supp_exp}), and the renderer is retrained on all three tasks; on the robot it reads only MoGe-3 geometry and the arm's kinematics.

\begin{table*}[t]
  \centering
  \caption{\textbf{Tasks in the digital twin.} Positions are in the robot base frame.}
  \label{tab:supp_twin_tasks}
  \footnotesize
  \begin{tabular}{p{0.11\textwidth}p{0.27\textwidth}p{0.28\textwidth}p{0.23\textwidth}}
    \toprule
    Task & Randomization & Scripted expert & Success \\
    \midrule
    Socket Plugging & Strip moved by $\pm25$\,mm in $x$ and $y$ and turned by $\pm5^\circ$; charger lying flat on the fixed-camera side, prongs within $\pm90^\circ$ of the robot; target outlet fixed & Grasp $58^\circ$ from vertical with the pads 5\,mm above the table; lift 12\,cm, flip prongs down, hover 20\,mm above the outlet, align, insert, release, retreat & Plug seated (within 0.8\,mm of the strip top, prongs vertical within $3^\circ$), charger stable, gripper clear \\
    Paper Cup Stacking & Three upside-down cups in a $31\times22$\,cm region, pairwise $\geq$125\,mm apart; the cup nearest the robot is the base & Top-down grasp 85\,mm above the table at a fixed opening ($g=0.64$); carry, lower until the cup nests, open, retreat; repeat for the second cup & Three nested cups centered within 8\,mm, upright within $5^\circ$, stable \\
    Block Stacking & Two cubes with uniform yaw, 0.28--0.62\,m from the base axis, $\geq$105\,mm apart and $\geq$30\,mm apart in $y$; the cube nearer the robot is the base & Top-down grasp 5\,mm above the cube center, square to its faces; lift $12\pm1$\,cm, carry, lower to 3\,mm above the base cube, open, retreat & Picked cube on the base within 20\,mm in $xy$ and 3\,mm in height, both still, gripper open and clear \\
    \bottomrule
  \end{tabular}
\end{table*}

\subsubsection{Training Configuration}
\label{sec:supp_hparams}

flex-$\pi$ and flex-$\pi$ + 4DTac fine-tune the same flex-$\pi$ LIBERO checkpoint on the 2{,}500 twin demonstrations with the shared settings of \cref{sec:supp_exp} and the settings in \cref{tab:supp_cfg_twin}, and run on the robot without further training; flex-$\pi$ uses the backbone schedule for its single parameter group. The renderer is retrained on all three tasks of the twin with the shared renderer settings.

\begin{table}[t]
  \centering
  \caption{\textbf{Training settings on the digital-twin data}, in addition to the shared settings (\cref{sec:supp_exp}). Identical for flex-$\pi$ and flex-$\pi$ + 4DTac except the tactile stream.}
  \label{tab:supp_cfg_twin}
  \resizebox{\linewidth}{!}{%
  \begin{tabular}{ll}
    \toprule
    Setting & Value \\
    \midrule
    Schedule & cosine, 250-step warm-up \\
    Peak LR (backbone / tactile) & $2\times10^{-5}$ / $1\times10^{-4}$ \\
    Demonstrations & 2{,}500 (policy and renderer) \\
    Stream present / joint probability & 0.5 / 0.5 \\
    Depth source & MoGe-3 on RGB, never simulator depth \\
    \bottomrule
  \end{tabular}}
\end{table}

\subsubsection{Setup and Evaluation}
\label{sec:supp_real_eval}

\paragraph{Cell and tasks.} The cell is the one reproduced by the digital twin (\cref{sec:supp_twin_build}): a UR5 (CB3) with a Robotiq 2F-85 gripper, a wrist and a third-person (fixed) Intel RealSense D435if camera, and no tactile or force/torque sensor (\cref{fig:supp_real_setup}). Each camera streams color at $1280\times720$ and 30\,fps, cropped and resized to $512\times512$ exactly as in the twin; sensor depth is not used by any learned policy. \textit{Block Stacking} places a 48\,mm cube on another; \textit{Paper Cup Stacking} nests three upside-down paper cups, whose thin walls crush under excess grip; \textit{Socket Plugging} picks up a charger lying on its side, reorients it, and inserts it into a power strip.

\paragraph{flex-$\pi$ and flex-$\pi$ + 4DTac.} Both models are deployed with the same settings (\cref{tab:supp_real_deploy}). The policy server runs on one NVIDIA RTX 4090 and MoGe-3 on a second one. Each inference predicts a chunk of 32 actions with 4 flow-matching steps. Chunks are executed with real-time chunking~\cite{black2025rtc}: the next chunk is computed while the current one runs, so a chunk executes a median of 14 actions before it is replaced. Actions are issued at 20\,Hz and tracked by the UR's joint servo (\texttt{servoJ}) at 125\,Hz, with the TCP speed capped at 0.5\,m/s and joint steps clamped to 1.25\,rad/s. For flex-$\pi$ + 4DTac, the frozen renderer runs inside the policy server at every inference (about 1.4\,Hz): it reads the arm's 8-D state, converted to gel-camera poses by the gripper kinematics, and MoGe-3 depth of the two current views. No image enters the renderer directly, and no sensor reading is used.

\begin{table}[t]
  \centering
  \caption{\textbf{Real-robot deployment of flex-$\pi$ and flex-$\pi$ + 4DTac.} Identical for both models except the tactile stream.}
  \label{tab:supp_real_deploy}
  \resizebox{\linewidth}{!}{%
  \begin{tabular}{ll}
    \toprule
    Setting & Value \\
    \midrule
    Inference hardware & RTX 4090 (policy), RTX 4090 (MoGe-3) \\
    Latency per inference (4DTac) & 723\,ms median, 735\,ms p95 \\
    Chunk / flow steps / CFG & 32 actions / 4 / 1.0 \\
    Execution & real-time chunking~\cite{black2025rtc}; median 14 actions per chunk \\
    Action rate / servo rate & 20\,Hz / 125\,Hz (\texttt{servoJ}) \\
    Speed limits & TCP 0.5\,m/s; joints 1.25\,rad/s \\
    Gripper (speed / force, 0--255) & 128 / 0 (Paper Cup Stacking); 128 / 120 (other tasks) \\
    Action budget & 800 (Block Stacking), 1{,}600 (others) at 20\,Hz \\
    Tactile stream (4DTac) & online renderer at every inference, from state + MoGe-3 depth \\
    \bottomrule
  \end{tabular}}
\end{table}

\paragraph{Safety.} The robot has no force sensing and runs no force or compliance control. On Socket Plugging, the final push is limited to 8\,mm in steps of 0.5\,mm and stops when the hand lags the plan by more than 2\,mm. A protective stop of the UR controller ends the trial without retry; the controller's safety settings are unchanged throughout.

\paragraph{Trials and scoring.} Every method runs 20 trials per task on 20 layouts that do not appear in the training data, set by hand and identical for every method: the positions of the three cups; the poses of the two cubes; and the pose of the charger, with the power strip near a fixed position. All methods share one time limit per trial, 40\,s for Block Stacking and 80\,s for Paper Cup Stacking and Socket Plugging (800 and 1{,}600 actions at 20\,Hz). A trial starts from the robot's start pose with the gripper open and ends when the task is done, the time limit is reached, or a protective stop occurs. It succeeds if the final state is reached, the gripper has released, and the state is stable for 3\,s, as judged by the operator on site. Success rates are in \cref{tab:real}. Pooled over the three tasks, flex-$\pi$ + 4DTac succeeds in 44 of 60 trials and flex-$\pi$ in 38; a two-sided Fisher exact test on these pooled counts gives $p=0.33$.

\paragraph{RoboAPI.} RoboAPI~\cite{pokebot2026roboapi} runs Pokebot's \texttt{poke-aurora-preview} model through its official runtime (\texttt{roboapi} 0.4.5)~\cite{pokebot2026roboapidocs} unmodified. It receives the same $448\times512$ two-view image as our policies, its 8-D end-effector state, and one instruction per task (\textit{``Stack the three paper cups together.''}, \textit{``pick up the charger and plug it into the power strip''}, \textit{``pick up one cube and place it on the other cube''}). Each call returns 40 absolute end-effector targets played at 30\,Hz and tracked by \texttt{servoL} at 100\,Hz, with a 0.5\,s pause between chunks; every trial opens a new session. Gripper force is 20/255 for the cups and 150/255 otherwise. Targets are clamped to the cell's workspace box.

\paragraph{Astra.} Astra~\cite{yang2026tactalent} (\texttt{gpt-6-astra}) is called zero-shot through the OpenAI Responses API with one stateless request per decision, the same two-view image, the robot and gripper state, the camera calibration, the trial's earlier actions, and two read-only geometry tools (ray--plane intersection and point projection). Each decision returns 1--4 absolute Cartesian moves or gripper commands, checked by a software guard against the workspace box and a speed and force cap of 40/255 and 20/255 on the gripper. Reasoning effort is medium for Paper Cup Stacking and Socket Plugging and low for Block Stacking; Socket Plugging also receives the trial's earlier views. One prompt is used for all tasks, frozen before the scored trials.

\paragraph{Code-as-Policies + 4DTac.} Each task has one Python controller~\cite{liang2023cap}, written offline by an LLM coding agent and frozen before evaluation; no language model runs on the robot. The controllers read contact quantities that 4DTac infers from the UR5's cameras, together with the gripper's measured opening. They stream joint targets from their own inverse kinematics to \texttt{servoJ} at 125\,Hz with a 20\,Hz policy step, use the gripper at speed 128 and force 120, and run under the same time limit as the other methods.

\paragraph{Rollouts.} \Cref{fig:real_qual_full} shows the full trials of \cref{fig:real_qual}. In Block Stacking, flex-$\pi$ sets the cube down off-center and it slides off after release. In Paper Cup Stacking, it nests the first cup but then re-grasps near the stack and never picks the third cup. In Socket Plugging, the prongs miss the outlet and the charger falls onto the table.

\subsection{Qualitative Figures}
\label{sec:supp_figs}

\begin{figure}[t]
  \centering
  \includegraphics[width=\linewidth]{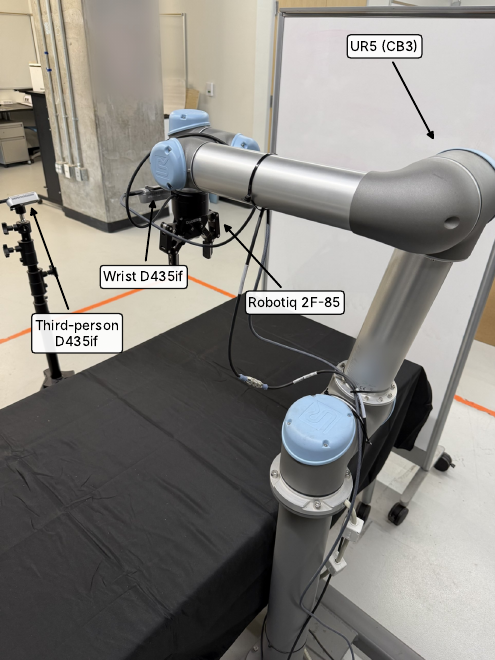}
  \caption{\textbf{Real-robot cell.} A UR5 (CB3) with a Robotiq 2F-85 gripper, a wrist and a third-person Intel RealSense D435if camera, and no tactile or force/torque sensor.}
  \label{fig:supp_real_setup}
\end{figure}

\begin{figure*}[t]
  \centering
  \includegraphics[width=0.75\textwidth]{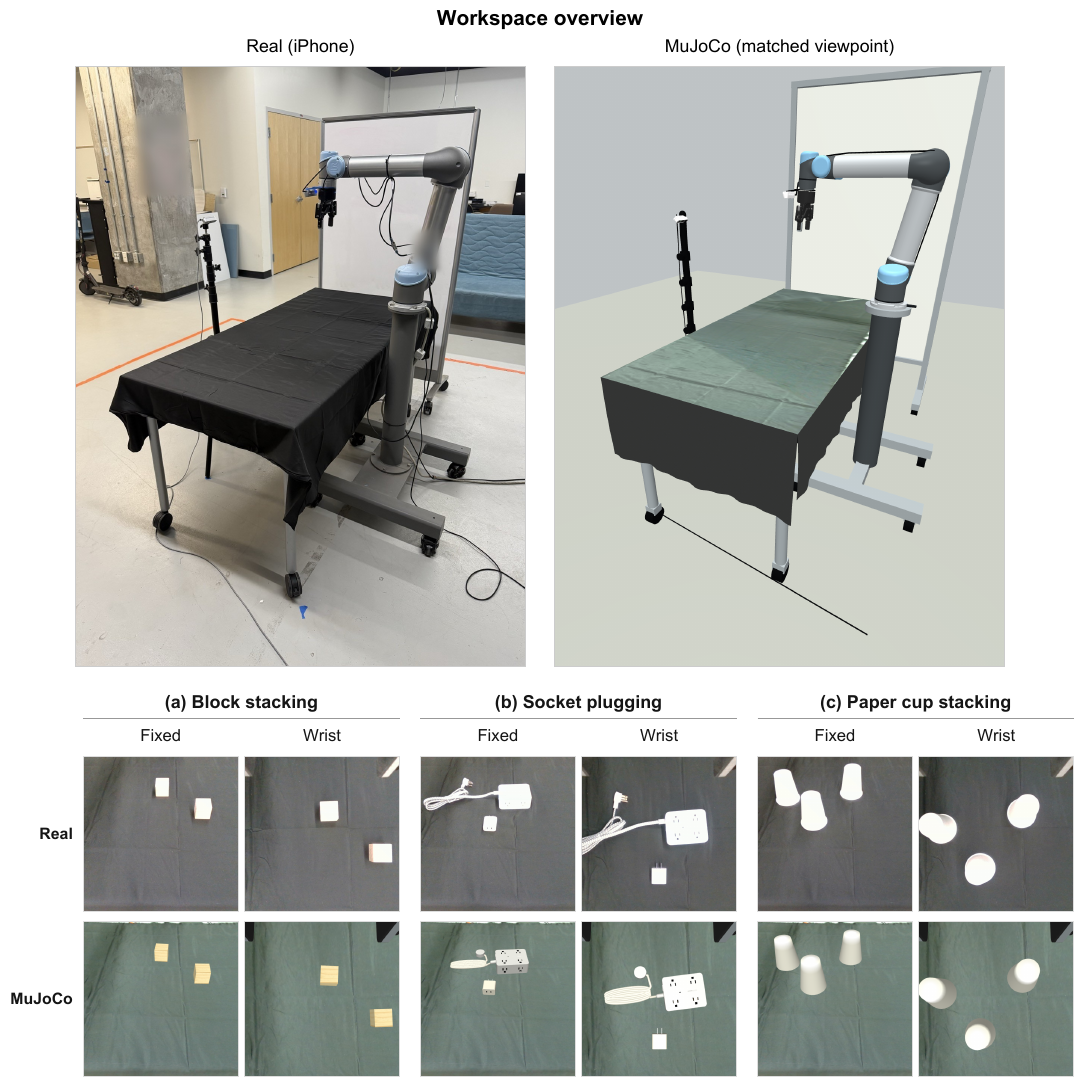}
  \caption{\textbf{Digital twin and real cell.} Top: the real cell and the MuJoCo twin rendered from a matched viewpoint. Bottom: for each task, the fixed and wrist camera views on the robot (Real) and in the twin (MuJoCo), after the same $512\times512$ crop.}
  \label{fig:supp_twin}
\end{figure*}

\begin{figure*}[t]
  \centering
  \includegraphics[width=\textwidth]{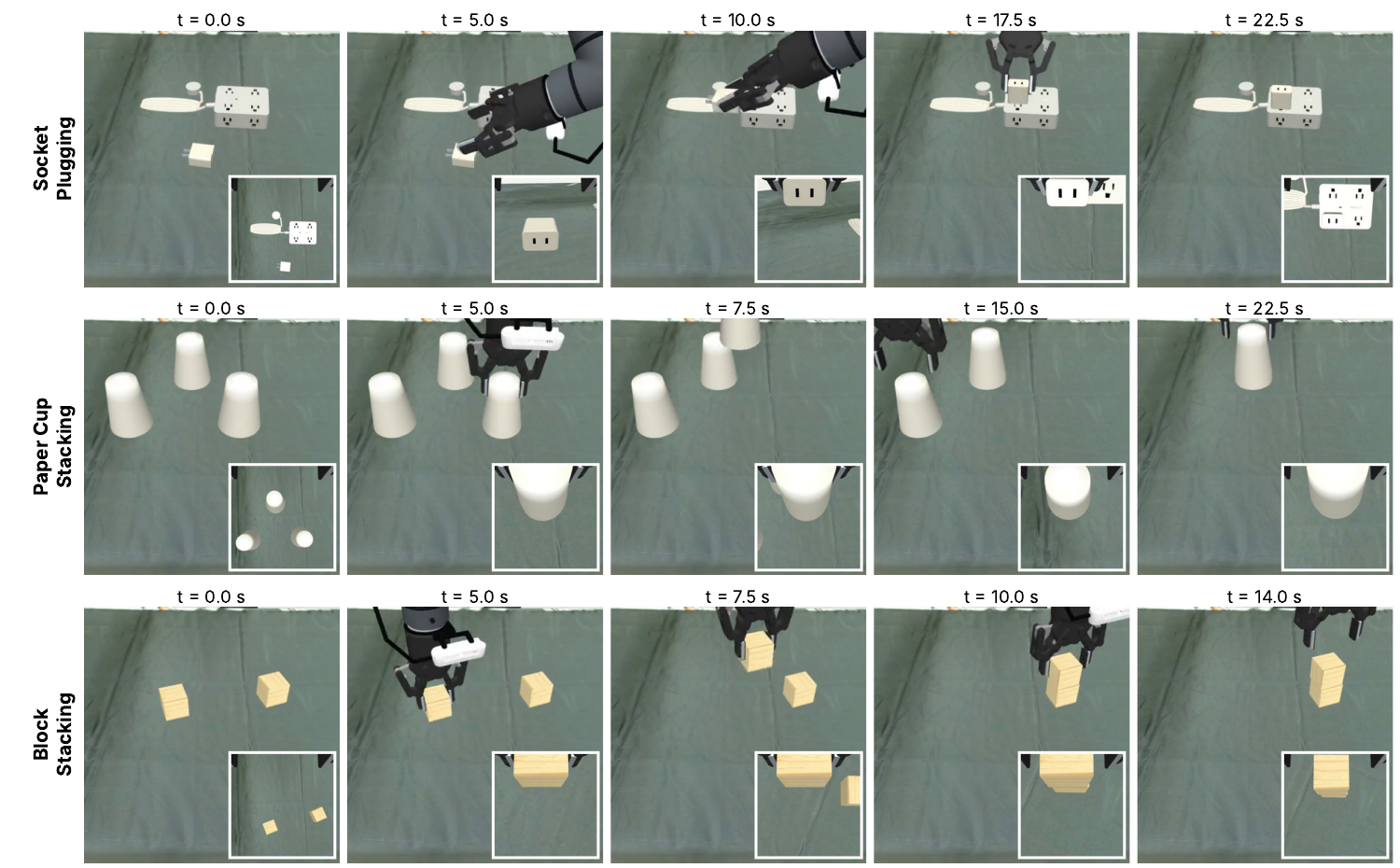}
  \caption{\textbf{Demonstrations generated in the digital twin.} Key frames of one scripted episode per task, rendered from the third-person camera with the wrist view inset; $t$ is the time since the episode started at the capture pose with the gripper open.}
  \label{fig:supp_twin_samples}
\end{figure*}

\begin{figure*}[t]
  \centering
  \includegraphics[width=\textwidth]{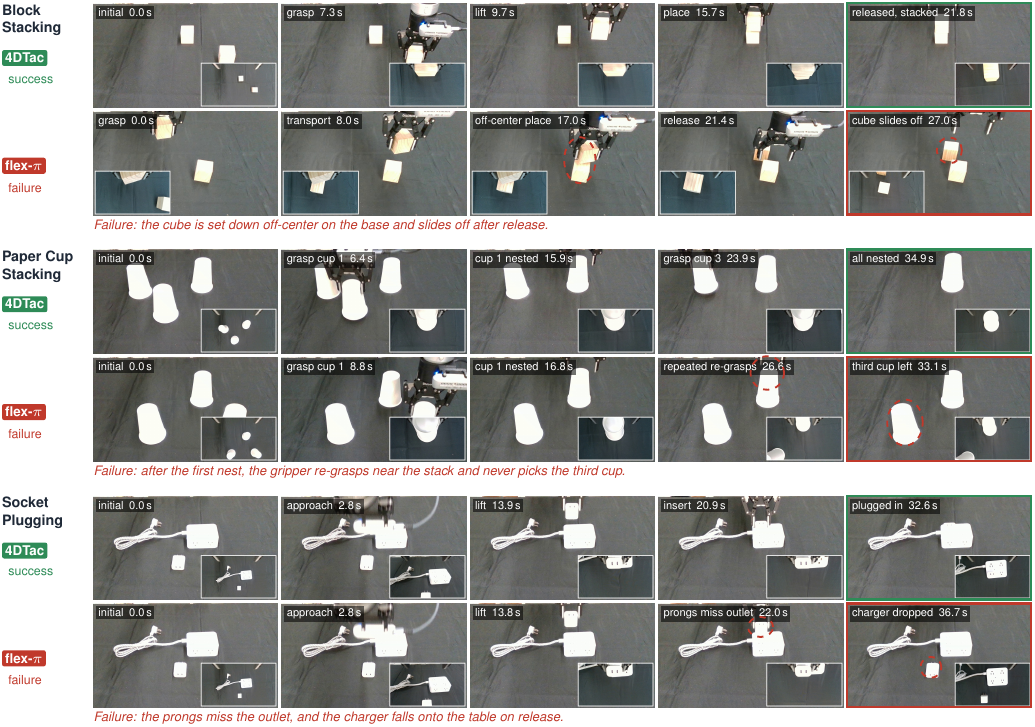}
  \caption{\textbf{Full real-robot rollouts for \cref{fig:real_qual}.} For each task, the successful 4DTac trial and the failed flex-$\pi$ trial, with five key frames each from the third-person camera and the wrist view inset; times are measured from the first frame shown. Dashed red ellipses mark where the flex-$\pi$ trial fails, and the outlined last frame shows the final state.}
  \label{fig:real_qual_full}
\end{figure*}

\begin{figure*}[p]
  \centering
  \includegraphics[height=0.85\textheight,keepaspectratio]{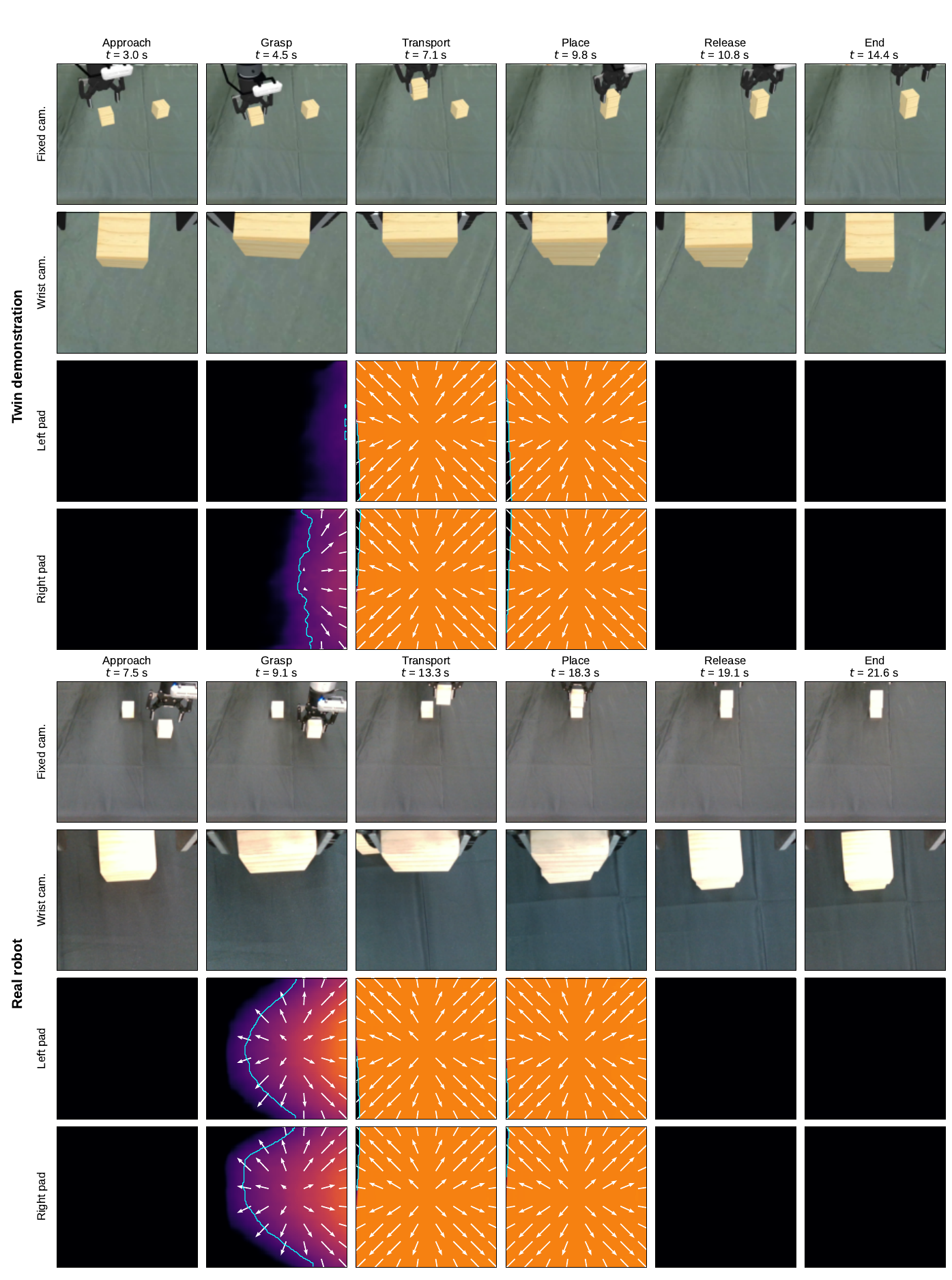}
  \caption{\textbf{Pseudo-tactile canvas in training and at inference: Block Stacking.} Fixed and wrist camera views with the rendered canvas of the left and right pads at key phases. Each pad tile shows the canvas of one gripper pad: black is no contact ($d=-1$), color is contact depth $d$, arrows are shear $(s_x,s_y)$, and the cyan line bounds the contact region. Top: a demonstration generated in the digital twin, with the canvas the frozen renderer produces for Stage-2 training. Bottom: a 4DTac trial on the real robot, with the canvas the same renderer produces online from MoGe-3 geometry and forward kinematics, without any tactile sensor. $t$ is measured from the start of each episode.}
  \label{fig:supp_tactile_blocks}
\end{figure*}

\begin{figure*}[p]
  \centering
  \includegraphics[height=0.9\textheight,keepaspectratio]{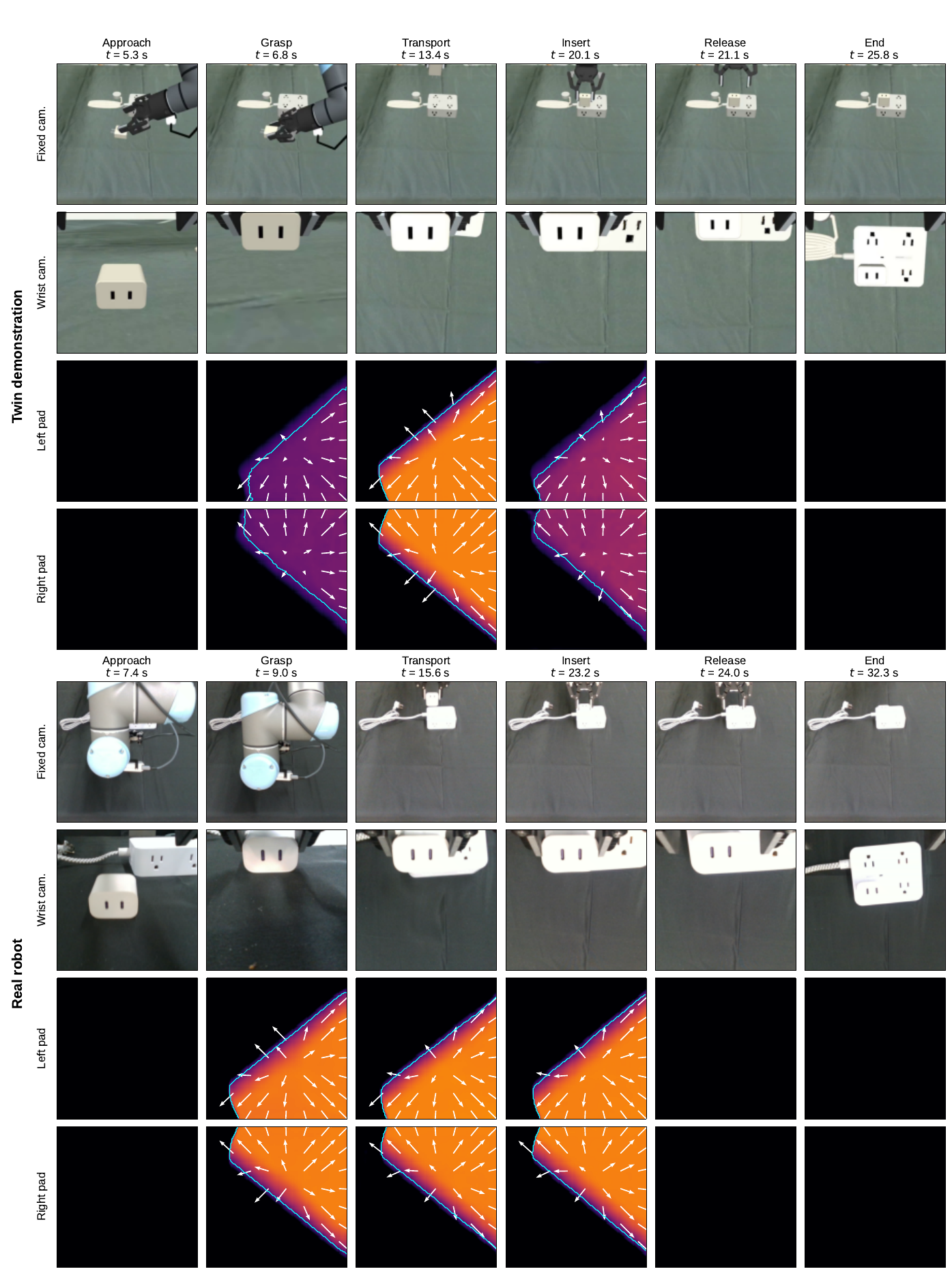}
  \caption{\textbf{Pseudo-tactile canvas in training and at inference: Socket Plugging.} Fixed and wrist camera views with the rendered canvas of the left and right pads at key phases. Layout as in \cref{fig:supp_tactile_blocks}: a twin demonstration (top, training) and a real-robot 4DTac trial (bottom, inference).}
  \label{fig:supp_tactile_socket}
\end{figure*}

\begin{figure*}[p]
  \centering
  \includegraphics[height=0.9\textheight,keepaspectratio]{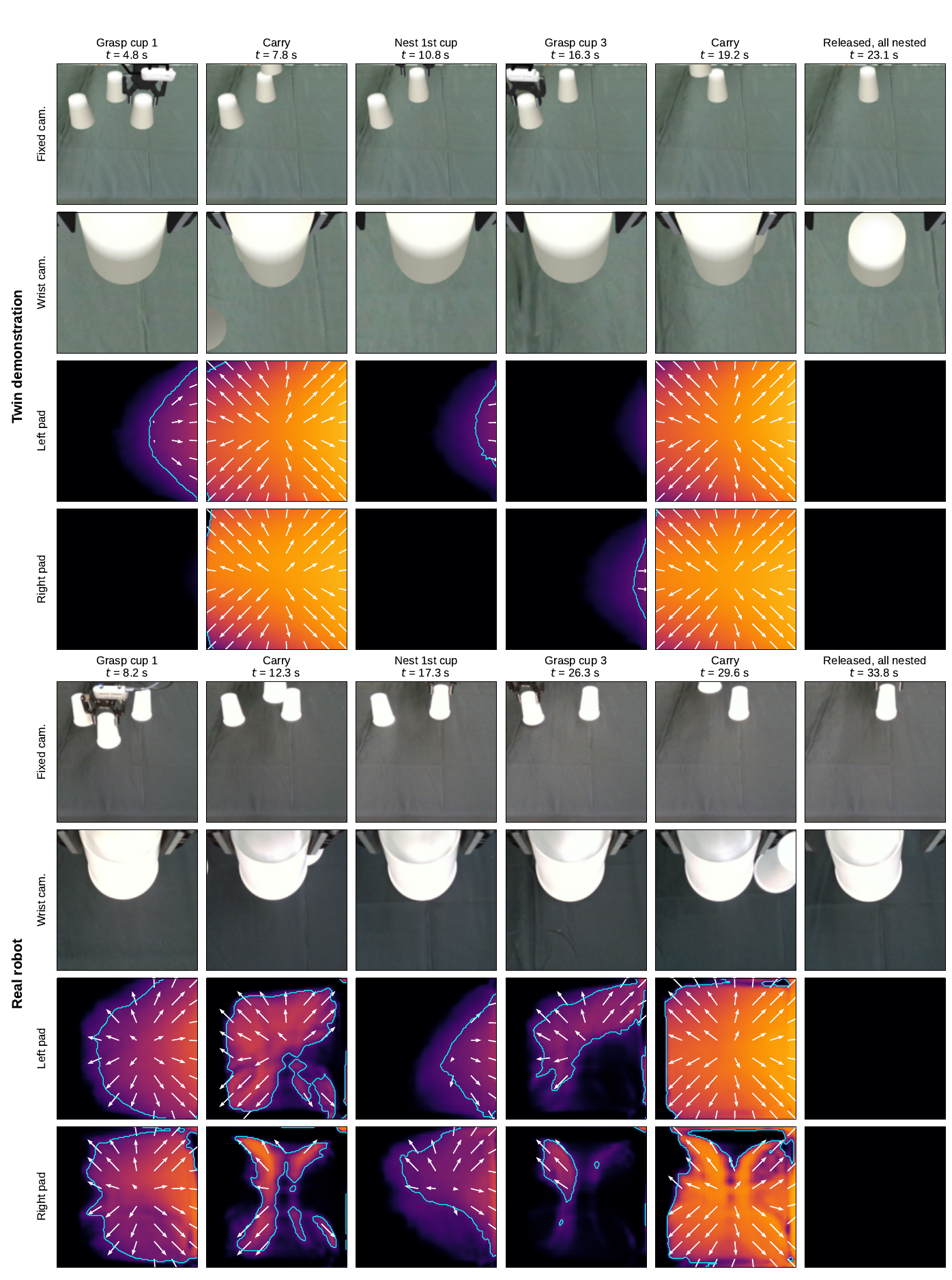}
  \caption{\textbf{Pseudo-tactile canvas in training and at inference: Paper Cup Stacking.} Fixed and wrist camera views with the rendered canvas of the left and right pads at key phases. Layout as in \cref{fig:supp_tactile_blocks}: a twin demonstration (top, training) and a real-robot 4DTac trial (bottom, inference).}
  \label{fig:supp_tactile_cups}
\end{figure*}

\Cref{fig:supp_real_setup} shows the real cell and \cref{fig:supp_twin} its digital twin; \cref{fig:supp_twin_samples} shows generated demonstrations; \cref{fig:real_qual_full} shows full real-robot rollouts; and \cref{fig:supp_tactile_blocks,fig:supp_tactile_socket,fig:supp_tactile_cups} show the pseudo-tactile canvas next to the camera views, in a twin demonstration (training) and in a real-robot trial (inference).

